\pdfoutput=1
\newif\ifanonymous\anonymousfalse
\newif\ifwithappendix\withappendixtrue
\newif\ifpagenumbers\pagenumberstrue

\makeatletter
\@ifundefined{ifanonymous}{\newif\ifanonymous\anonymousfalse}{}
\@ifundefined{ifwithappendix}{\newif\ifwithappendix\withappendixtrue}{}
\@ifundefined{ifpagenumbers}{\newif\ifpagenumbers\pagenumberstrue}{}
\makeatother

\documentclass{article}
\usepackage{ijcai27}
\ifpagenumbers
\fi
\usepackage{times}
\usepackage{soul}
\usepackage{url}
\usepackage[hidelinks]{hyperref}
\usepackage[utf8]{inputenc}
\usepackage[small]{caption}
\usepackage{graphicx}
\usepackage{amsmath}
\usepackage{amssymb}
\usepackage{amsthm}
\usepackage{booktabs}
\usepackage{multirow}
\usepackage{algorithm}
\usepackage{algpseudocode}
\usepackage{tikz}
\usepackage{xcolor}
\usepackage{colortbl}
\ifanonymous
\usepackage[switch]{lineno}
\linenumbers
\fi

\title{DualGate: Early Stopping for Reasoning Language Models via Selective KV Cache Probing}

\ifanonymous
\author{
    Anonymous Submission
    \affiliations
    Paper under double-blind review
}
\else
\author{
    Deyu Kong
    \and
    Ping Yu\thanks{Corresponding author.}
    \affiliations
    State Key Laboratory for Novel Software Technology at Nanjing University\\
    School of Computer Science, Nanjing University\\
    Nanjing, China
    \emails
    \{dykong@smail, yuping@\}.nju.edu.cn
}
\fi

\begin{document}

\maketitle
\ifpagenumbers
\thispagestyle{plain}
\fi

\begin{abstract}
Reasoning language models often continue thinking after their answers
have stabilized, yet convergence does not guarantee correctness, and
generating trial answers to check whether to stop adds decoding overhead
and complicates state restoration in hybrid recurrent architectures.
We present \textbf{DualGate}, an adaptive early-stopping framework that
separates redundancy detection from correctness prediction through
selective key-value (KV) cache probing. The first gate monitors
representation drift, relative KV norm, and page-level cache similarity
for sustained signs of redundancy; only then does the second gate
activate a learned, read-only probe that queries the KV cache of
full-attention layers to predict whether stopping would yield a correct
answer. DualGate ends reasoning only when both gates agree, avoiding
trial decoding and state rollback.
In offline replay on Qwen3.5-9B (using checkpoints subsampled by
completed trace length), the three-probe ensemble saves 72.1\%, 43.1\%,
and 13.8\% of total tokens on GSM8K, MATH-500, and AIME, with paired
95\% accuracy-delta lower bounds exceeding $-1$ percentage point on
each benchmark. In a separate live test on 16 paired problems at a 2K
cap, DualGate yields a $1.59\times$ speedup.
\end{abstract}

\section{Introduction}

Giving a reasoning language model more time to think can help it explore alternative solutions and correct earlier mistakes~\cite{muennighoff2025s1}. Yet models often continue reasoning long after their answers have stabilized, a behavior known as \emph{overthinking}~\cite{chen2024overthinking}. In our analysis of Qwen3.5-9B, 79.4\% of thinking tokens on GSM8K and 83.0\% on MATH-500 occur after answer stabilization. On AIME, 94.6\% of trajectories reach the 8,192-token limit without ending the reasoning phase naturally. How can a model stop early when further reasoning is unlikely to help while retaining the opportunity to correct a mistake?

A fixed token budget is a simple way to limit reasoning costs~\cite{muennighoff2025s1}, but a cap that works well on one task can be too restrictive on another. In our experiments, reducing the budget from 8,192 to 2,048 tokens changes GSM8K accuracy from 93.5\% to 95.0\% while reducing AIME accuracy from 46.7\% to 13.3\%. Adaptive methods such as DEER~\cite{yang2025deer} instead generate trial answers at intermediate checkpoints to decide whether to stop. Each trial requires additional decoding. If the model resumes reasoning, the engine must also preserve or restore the pre-trial state. This is particularly challenging in hybrid architectures such as Qwen3.5-9B, whose recurrent layers update a fixed-size state in place~\cite{yang2025gateddeltanet}.

Probing internal representations offers a way to estimate correctness without generating a trial answer~\cite{zhang2025reasoningknow}. In particular, One-Token Verification (OTV)~\cite{zhuang2026otv} uses a learned token to query the model's key-value (KV) cache. For early stopping, however, the cost of even a single-token query accumulates over a long reasoning trace. This raises a second question: \emph{which checkpoints warrant verification?}

Our starting point is that \emph{reasoning convergence does not imply answer correctness}. A model can repeatedly revisit an incorrect solution even when further reasoning could lead it to recover. Our AIME ablation illustrates the trade-off (Table~\ref{tab:exp3-main}). Stopping on redundancy alone reduces accuracy from 46.7\% to 38.3\%. On the same archived checkpoints, the conservative ensemble achieves 48.3\% with 1.2 verification decisions per trace. A simple alternative is to check less frequently. We test whether this also preserves token savings.

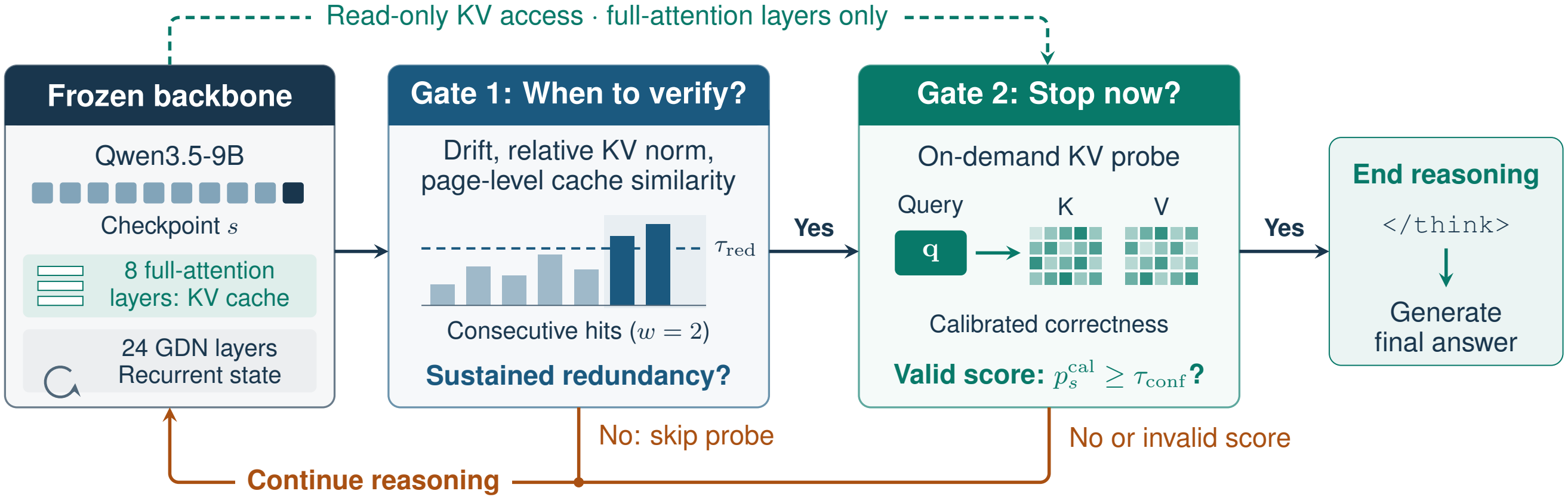
\begin{figure*}[t]
  \centering
  \resizebox{\textwidth}{!}{
\definecolor{dgInk}{HTML}{19364D}
\definecolor{dgBlue}{HTML}{1B597F}
\definecolor{dgTeal}{HTML}{087969}
\definecolor{dgOrange}{HTML}{A95012}
\definecolor{dgSlate}{HTML}{506779}
\begin{tikzpicture}[x=1pt,y=-1pt,>=stealth,draw=dgInk,text=dgInk,
  font=\sffamily\fontsize{9}{10}\selectfont,inner sep=0pt,
  title/.style={font=\sffamily\bfseries\fontsize{10}{11}\selectfont,text=white},
  smalltxt/.style={font=\sffamily\fontsize{8}{9}\selectfont},
  flow/.style={->,line width=1.1pt,rounded corners=3pt},
  back/.style={flow,draw=dgOrange},
  read/.style={flow,draw=dgTeal,dash pattern=on 3pt off 2pt}]
\draw[read] (55,22) -- (55,6) -- (348,6) -- (348,22);
\node[fill=white,inner xsep=5pt,text=dgTeal] at (201,6)
  {Read-only KV access $\cdot$ full-attention layers only};
\foreach \a/\b/\col/\heading in {
  0/110/dgInk/Frozen backbone,
  128/255/dgBlue/Gate 1: When to verify?,
  285/412/dgTeal/Gate 2: Stop now?}{
  \filldraw[rounded corners=4pt,draw=\col!65,fill=\col!4,line width=.65pt]
    (\a,22) rectangle (\b,136);
  \fill[rounded corners=4pt,fill=\col] (\a,22) rectangle (\b,42);
  \fill[fill=\col] (\a,37) rectangle (\b,42);
  \node[title] at ({(\a+\b)/2},32) {\heading};
}
\node at (55,52) {Qwen3.5-9B};
\foreach \j in {0,...,9}{
  \fill[rounded corners=1pt,fill=dgBlue!55] ({9+9.3*\j},61) rectangle ++(7,7);}
\fill[fill=dgInk,rounded corners=1pt] (92.7,61) rectangle ++(7,7);
\node[smalltxt] at (55,76) {Checkpoint $s$};
\fill[fill=dgTeal!13,rounded corners=2pt] (6,85) rectangle (104,106);
\foreach \j in {0,1,2}{
  \draw[draw=dgTeal,fill=white] (11,{89+5*\j}) rectangle ++(15,3);}
\node[smalltxt,text=dgTeal,align=center] at (65,95.5) {8 full-attention\\layers: KV cache};
\fill[fill=dgSlate!11,rounded corners=2pt] (6,110) rectangle (104,131);
\draw[->,draw=dgSlate,line width=.9pt] (22,124) arc[start angle=45,end angle=355,radius=5pt];
\node[smalltxt,align=center] at (65,120.5) {24 GDN layers\\Recurrent state};
\node[align=center] at (191.5,56) {Drift, relative KV norm,\\page-level cache similarity};
\fill[fill=dgBlue!10] (200,72) rectangle (234,103);
\foreach \i/\h in {0/7,1/13,2/10,3/17,4/12,5/23,6/27}{
  \fill[fill=dgBlue!42] ({142+12*\i},102) rectangle ++(8,-\h);}
\foreach \i/\h in {5/23,6/27}{
  \fill[fill=dgBlue] ({142+12*\i},102) rectangle ++(8,-\h);}
\draw[draw=dgSlate] (139,102) -- (234,102);
\draw[draw=dgBlue,densely dashed,line width=.8pt] (139,83) -- (234,83);
\node[smalltxt] at (244,83) {$\tau_{\rm red}$};
\node[smalltxt] at (191.5,111) {Consecutive hits ($w=2$)};
\node[text=dgBlue] at (191.5,126) {\textbf{Sustained redundancy?}};
\node at (348.5,53) {On-demand KV probe};
\node[smalltxt] at (309,69) {Query};
\fill[rounded corners=2pt,fill=dgTeal] (297,77) rectangle (321,92);
\node[text=white] at (309,84.5) {$\mathbf{q}$};
\draw[flow,draw=dgTeal] (324,84.5) -- (339,84.5);
\foreach \j/\name in {0/K,1/V}{
  \node[smalltxt] at ({354+32*\j},69) {\name};
  \foreach \r in {0,1,2,3}{
    \foreach \c in {0,1,2,3,4}{
      \pgfmathtruncatemacro{\shadeval}{20+mod(31*\r+23*\c+17*\j,70)}
      \fill[fill=dgTeal!\shadeval] ({342+32*\j+5*\c},{76+5*\r}) rectangle ++(4,4);}}}
\node[smalltxt] at (348.5,108) {Calibrated correctness};
\node[text=dgTeal] at (348.5,125) {\textbf{Valid score:} $p_s^{\rm cal}\geq\tau_{\rm conf}$\textbf{?}};
\draw[flow] (110,84) -- (128,84);
\foreach \a/\b in {255/285,412/442}{
  \draw[flow] (\a,84) -- (\b,84);
  \node[smalltxt] at ({(\a+\b)/2},76) {\textbf{Yes}};}
\filldraw[fill=dgTeal!8,draw=dgTeal,rounded corners=4pt] (442,46) rectangle (520,122);
\node[align=center,text=dgTeal] at (481,59) {\textbf{End reasoning}};
\node at (481,75) {\texttt{</think>}};
\draw[flow,draw=dgTeal] (481,83) -- (481,96);
\node[align=center] at (481,109) {Generate\\final answer};
\draw[back] (348.5,136) -- (348.5,161) -- (55,161) -- (55,136);
\draw[draw=dgOrange,line width=1.1pt] (191.5,136) -- (191.5,161);
\fill[fill=dgOrange] (191.5,161) circle (1.7pt);
\node[anchor=west,text=dgOrange] at (198,146) {No: skip probe};
\node[anchor=west,text=dgOrange] at (355,146) {No or invalid score};
\node[fill=white,inner xsep=4pt,text=dgOrange] at (123,161) {\textbf{Continue reasoning}};
\end{tikzpicture}}
  \caption{Selective verification in DualGate (Qwen3.5-9B). After the minimum reasoning length, Gate 1 triggers a probe only when redundancy persists across $w$ checkpoints (illustrated for $w=2$). Gate 2 reads the KV cache (dashed arrow) without changing recurrent states. If either check fails, reasoning continues without rollback.}
  \label{fig:arch}
\end{figure*}

We propose \textbf{DualGate} (Figure~\ref{fig:arch}), an adaptive early-stopping framework that separates \emph{when to verify} from \emph{whether to stop}. The first gate monitors representation drift, relative KV norm, and page-level cache similarity for sustained signs of redundancy. Only then does the second gate query the KV cache to predict whether ending reasoning at the current checkpoint would yield a correct final answer. If the calibrated probability meets the threshold, the model proceeds to answer generation. Otherwise, it continues reasoning.

\subsubsection*{Contributions}
\begin{itemize}
  \item We separate scheduling from verification and compare the same verifier under learned and periodic schedules.
  \item We adapt active KV probing to full-attention layers of a hybrid model, avoiding recurrent-state updates during verification.
  \item We report paired replay results, a 300-question holdout, HumanEval unit tests and a separate live timing study.
\end{itemize}

\section{Related Work}

\paragraph{Overthinking Mitigation and Early Exit.}
Budget forcing~\cite{muennighoff2025s1} provides a simple compute control. DEER~\cite{yang2025deer} tests confidence in a decoded trial answer. LearnStop~\cite{dong2026learnstop} combines trial confidence with answer stability and other prefix features. Other work examines adaptive exit patterns~\cite{sun2025refrain,wei2025stopspinning}, semantic convergence~\cite{min2026semantic}, or activation steering~\cite{chen2025seal}. These distinctions matter on AIME, where repeated answers can be wrong. We evaluate consecutive answer agreement as a scalar control, without claiming to reproduce LearnStop.

\paragraph{What does the verifier predict?}
Representation probes can predict eventual success even before generation~\cite{afzal2025knowing}, so discrimination may reflect problem difficulty. Following work on hidden-state verification~\cite{zhang2025reasoningknow,piotrowski2025lilave,li2026hsrm} and KV reuse~\cite{xing2026beyondspeedup}, we compare readouts on the same forced-answer target. OTV~\cite{zhuang2026otv} already queries the cache with a learned token and low-rank adapters. Our contribution is deciding when to issue that query and isolating it from recurrent updates. Periodic controls share the trained probe to isolate scheduling.

\paragraph{Speculative Decoding and Length Inflation.}
Speculative decoding~\cite{leviathan2023speculative,li2025eagle3,pan2025specreason} accelerates per-token decoding ($\overline{\text{TPOT}}$). Recent training-free lossy verification (AdaptiveSpec~\cite{urban2026adaptivespec}) relaxes strict token matching via target probability margins, yet Wang et al.~\shortcite{wang2026lengthinflation} warn that unconstrained relaxation causes severe \emph{length inflation} and closure collapse. We evaluate closure and length alongside speed under constrained relaxation.

\section{Method}
\label{sec:method}

\subsection{Zero-Perturbation Dual-Channel Perception}
\label{sec:method:perception}

As illustrated in Fig.~\ref{fig:arch}, consider an $L$-layer reasoning LLM generating a thinking trace before a delimiter \texttt{</think>} (or \texttt{<channel|>}). In hybrid architectures such as \texttt{Qwen3.5-9B}, only a sparse subset of anchor layers $\mathcal{L}_{\text{full}} \subset \{1,\dots,L\}$ (8 of 32 layers: $\{3,7,11,15,19,23,27,31\}$) maintain explicit full-attention KV caches, while the remaining layers update fixed-size Gated DeltaNet recurrent states. DualGate enforces three low-intrusion invariants: (1) \emph{frozen base weights}, (2) \emph{strictly read-only KV access} with zero writeback to main cache slots, and (3) \emph{exact $0.0$ per-token logit perturbation} when no stop action fires.

\paragraph{Channel 1: Statistical Features and Fitted Scorer (Plan C).}
During live decoding, at causal thinking checkpoints $\{s_1, s_2, \dots\}$ (defined purely over generated prefix tokens, e.g., every 256 tokens or at paragraph boundaries), Channel 1 aggregates lightweight signals over $\mathcal{L}_{\text{full}}$:
\begin{align}
  \Delta_{\text{step}}(s) &= 1 - \cos\!\left(\bar{\mathbf{u}}_s,\, \bar{\mathbf{u}}_{s-1}\right), \label{eq:ch1-sig1} \\
  \tilde{\nu}_{K,t}^{(l)} &= \frac{\bar{\nu}_{K,t}^{(l)}}{\frac{1}{|\mathcal{W}_r|}\sum_{j \in \mathcal{W}_r} \bar{\nu}_{K,j}^{(l)} + \varepsilon}, \label{eq:ch1-sig2} \\
  S_{\max}^{(l)}(s) &= \max_{j \in \mathcal{I}_{\text{hist}}(s)} \cos\!\left(\mathbf{z}_s^{(l)},\, \mathbf{z}_j^{(l)}\right), \label{eq:ch1-sig3}
\end{align}
where $\bar{\mathbf{u}}_s$ is the pooled hidden/value summary of thinking block $s$ (capturing step-wise representation drift, alongside layer-wise drift $\Delta_{\text{depth}}^{(l)}$), $\tilde{\nu}_{K,t}^{(l)}$ and $\tilde{\nu}_{V,t}^{(l)}$ normalize the current $\ell_2$ key/value vector norms against a recent window $\mathcal{W}_r$, and $S_{\max}^{(l)}$ computes the maximum cosine similarity against historical page/block summaries excluding a local radius $\delta_{\text{loc}}$ to detect reflection loops.

The training target is one if the forced answer at this and every later retained checkpoint matches the final answer (last forced answer for unclosed traces). We fit class-balanced logistic regression on training roots and calibrate on separate roots. This target can label a stable error as redundant. Gate 2 instead predicts whether the current forced answer matches the gold reference.

Although normalized attention entropy $\tilde{H}_t^{(l)}$ is often used in prior analysis, modern FlashAttention-2 kernels never materialize full attention matrices in HBM. Our full 18-configuration leave-one-out ablation (Sec.~\ref{sec:exp:signals}\ifwithappendix, Appendix~\ref{app:signals}\fi) reveals that computing exact attention entropy inflates forward latency by $+18.0\%$--$+287.3\%$, whereas dropping it (\textbf{Plan C}) costs at most $0.46\,\text{pp}$ AUROC on the primary redundancy target (and improves MATH-500 by $+0.35\,\text{pp}$). We therefore disable attention entropy at deployment and fit a minimal logistic linear scorer $r_s = g_{\text{red}}(\mathbf{z}_s^{\text{stat}}) \in [0,1]$ exclusively on \emph{position-free} internal features to prevent length-bias confounding across difficulty levels.

\paragraph{Channel 2: Bypass-Isolated Active KV Probe.}
Low drift and high cache similarity cannot distinguish a \emph{converged correct answer} from a \emph{confident wrong loop}. On demand, Channel 2 executes a single-token read-only query over the accumulated full-attention KV cache using a learnable probe embedding $\mathbf{e}_{\text{probe}} \in \mathbb{R}^d$, a compact regression head, and context-gated Q/K/V LoRA adapters ($r=8$) mounted \emph{only} on the 8 full-attention anchor layers $\mathcal{L}_{\text{full}}$ ($1.99\text{M}$ parameters total):
\begin{equation}
  \mathbf{W}'(\mathbf{x}) = \mathbf{W}_{\text{base}}\mathbf{x} + \mathbb{I}[\text{probe\_ctx}] \cdot \frac{\alpha}{r}\mathbf{B}\mathbf{A}\mathbf{x}.
  \label{eq:gated-lora}
\end{equation}
During normal decoding, $\mathbb{I}[\text{probe\_ctx}]=0$, guaranteeing bit-exact main-path invariance ($\max|\Delta\text{logits}|=0.0$). During an on-demand check, the probe reads a read-only view of the 8-layer KV cache into an isolated branch—\textbf{never touching or overwriting the 24 GDN recurrent layers}—and discards its temporary branch immediately after outputting a score $u_s$. To directly answer the online early-stopping decision (``\emph{if we stop right now, will the answer be correct?}''), Channel 2 is supervised on checkpoint-level early-stop correctness $y_{\text{ckpt-corr}} \in \{0,1\}$ and calibrated via monotone Platt scaling on an independent calibration split to yield $p_s^{\text{cal}} = \psi_{\text{cal}}(u_s) \in [0,1]$.

\subsection{Fail-Closed Dual-Gate Early Stopping \& Speculative Synergy}
\label{sec:method:dualgate}

\begin{algorithm}[t]
\caption{DualGate Online Read-Only Early Stopping}
\label{alg:dualgate}
\footnotesize
\begin{algorithmic}[1]
\Require Frozen LLM $\mathcal{M}$, KV cache $\mathcal{C}$, Ch1 scorer $g_{\text{red}}$, Ch2 probe $\mathcal{P}_{\text{kv}}$ with calibrator $\psi_{\text{cal}}$, thresholds $(\tau_{\text{red}}, \tau_{\text{conf}})$, guard $(L_{\min}, w, L_{\max})$
\State Prefill prompt into $\mathcal{C}$; set $\text{in\_think}\gets\text{True}$, $n_{\text{hit}}\gets 0$
\While{not \texttt{<eos>} and length $< L_{\text{total}}$}
  \State Generate next token(s) via standard or speculative step; append to $Y$
  \If{generated token is \texttt{</think>}}
    \State $\text{in\_think}\gets\text{False}$
  \EndIf
  \If{\textbf{not} $\text{in\_think}$}
    \State \textbf{continue} \Comment{Strict isolation of answer/code zone}
  \EndIf
  \If{thinking length $\ge L_{\max}$}
    \State Inject \texttt{</think>}; $\text{in\_think}\gets\text{False}$
  \ElsIf{causal checkpoint $s$ reached}
    \State $r_s \gets g_{\text{red}}(\mathbf{z}_s^{\text{stat}})$; $n_{\text{hit}} \gets (r_s \ge \tau_{\text{red}}) \ ? \ n_{\text{hit}}+1 : 0$
    \If{$t_s \ge L_{\min}$ \textbf{and} $n_{\text{hit}} \ge w$} \Comment{Gate 1 ($G_{\text{red}}=1$)}
      \State Run read-only Ch2 on $\mathcal{C}_{\text{ro}}$ ($\mathbb{I}[\text{probe\_ctx}]=1$); $p_s^{\text{cal}}\gets \psi_{\text{cal}}(u_s)$
      \If{$p_s^{\text{cal}}$ is finite \textbf{and} $p_s^{\text{cal}} \ge \tau_{\text{conf}}$} \Comment{Gate 2 ($G_{\text{conf}}=1$)}
        \State Inject \texttt{</think>} in place (0 rollback); $\text{in\_think}\gets\text{False}$
      \Else \Comment{Intercept wrong loop / Fail-Closed}
        \State Reset $n_{\text{hit}}\gets 0$; continue thinking
      \EndIf
    \EndIf
  \EndIf
\EndWhile
\end{algorithmic}
\end{algorithm}

At each causal checkpoint $s$, DualGate applies a two-stage decision (Algorithm~\ref{alg:dualgate}):
\begin{align}
  G_{\text{red}}(s) &= \mathbb{I}[t_s \ge L_{\min}] \land \mathbb{I}[n_{\rm hit}(s)\ge w], \\
  G_{\text{conf}}(s) &= \mathbb{I}\!\left[p_s^{\text{cal}} \text{ finite} \land p_s^{\text{cal}} \ge \tau_{\text{conf}}\right].
\end{align}
The hit counter resets after a failed check or a subthreshold redundancy score. When $G_{\text{red}}=0$, Channel 2 is bypassed with zero extra cost. When $G_{\text{red}}=1$ and $G_{\text{conf}}=1$, the engine injects \texttt{</think>} into the sampling stream and immediately enters answer generation, reusing the full KV and GDN state with zero recomputation or rollback. When $G_{\text{red}}=1$ and $G_{\text{conf}}=0$, the controller intercepts a premature stop on an immature or erroneous loop and allows further reasoning. Importantly, Gate 2 obeys strict \textbf{Fail-Closed} semantics: any probe timeout, missing value, or non-finite output forces $G_{\text{conf}}=0$. All thresholds $(\tau_{\text{red}}, \tau_{\text{conf}})$ are calibrated solely on the calibration split under a non-inferiority accuracy tolerance and frozen across all test benchmarks.

\paragraph{Orthogonal Synergy with Speculative Decoding.}
Because end-to-end latency decomposes as $T_{\text{total}} \approx T_{\text{prefill}} + (N_{\text{think}} + N_{\text{ans}})\cdot \overline{\text{TPOT}}$, DualGate reduces $N_{\text{think}}$ while speculative decoding (e.g., native MTP in \texttt{Qwen3.5-9B} or EAGLE-3 in \texttt{Qwen3-8B}) reduces $\overline{\text{TPOT}}$. Moreover, to prevent the length inflation of unconstrained margin relaxation ($m_j = p_{\text{target}}(d_j)/p_{\text{target}}(\text{top}_1^{(j)}) \ge \kappa$)~\cite{urban2026adaptivespec,wang2026lengthinflation}, we guard relaxed acceptance with a request-level cumulative log-divergence budget $D_{\text{acc}} \le B_{\max}$ (decaying by $\gamma=0.70$ upon lossless acceptance/correction) and closure/reflection guards ($\mathcal{V}_{\text{close}}, \mathcal{V}_{\text{refl}}$):
\begin{equation}
\begin{aligned}
  \text{Accept}(d_j) \iff &\text{Lossless}(d_j) \lor \big(m_j \ge \kappa \\
  &\land \neg\text{Guard}(j) \land D_{\text{acc}} + \delta_j \le B_{\max}\big),
\end{aligned}
\end{equation}
where $\delta_j = -\log(\max(m_j, \varepsilon))$ (full algorithm and cross-architecture evaluation in\ifwithappendix~Appendix~\ref{app:spec}\else~supplementary material\fi).

\section{Experiments}
\label{sec:experiments}

\subsection{Experimental Setup and Rigor Protocol}

\paragraph{Models and Environment.}
Model inference runs on NVIDIA RTX A6000 (48\,GB GDDR6) GPUs using PyTorch 2.10, Transformers 5.5.3, and vLLM 0.19.0 (FlashAttention-2). We evaluate three distinct architectures: (1) \texttt{Qwen3.5-9B} (32 layers: 24 GDN + 8 full-attention anchor layers, built-in MTP head, severe overthinking regime, official sampling $T=1.0, \text{top\_p}=0.95, \text{top\_k}=20, \text{presence\_penalty}=1.5$, 8,192 cap); (2) \texttt{gemma-4-E4B-it} (42 layers, 7 full-attention layers, compact-thinking negative-condition control, $T=0.6$); and (3) \texttt{Qwen3-8B + EAGLE-3} (36 full-attention layers, cross-architecture speculative control).

\paragraph{Zero-Overlap Benchmarks and Statistical Audits.}
Using normalized problem-stem hashing (seed 42), we freeze strictly disjoint splits with \textbf{zero problem overlap}: Train (350 problems / 700 rollouts from GSM8K + MATH L1--L5), Calibration (150 problems / 300 rollouts), GSM8K-Test (200 problems), MATH-500 (500 problems, L1--L5), zero-shot AIME 2024+2025 (60 problems / 240 rollouts), HumanEval (164 Python tasks), plus an untouched \textbf{300-problem confirmative GSM8K holdout set} evaluated once with completely frozen weights and thresholds. All neural probes are trained across 3 seeds (42, 43, 44). We count thinking, answer and formatting tokens, including rejected trial outputs for DEER. The DEER reference imputes 16 tokens for forced answers, whereas KV replay uses recorded completion length plus eight. Accuracy deltas use 1,000-iteration problem-root bootstrap 95\% CIs and a $1.0\,\text{pp}$ non-inferiority margin against the \emph{Full-Budget Reference} (forced closure at 8,192 tokens so unclosed truncations never artificially inflate early-stopping gains). Our DEER adaptation uses real vLLM trials at ten thresholds from 0.50 to 0.99.

\paragraph{Replay boundary.}
The collector appends the final thinking position to a 128-token grid and retains at most 16 evenly spaced indices using completed length. Thus the candidate schedule contains future information even with prefix-only features. Replay uses the last recorded answer for unclosed traces and estimates forced-answer cost as completion length plus eight tokens. Only the separate live loop directly tests online scheduling. Core splits informed development. The GSM8K holdout tests transfer under the same replay procedure.

\subsection{Signal Audit and Active KV Probe Comparison}
\label{sec:exp:signals}

\begin{table}[t]
  \centering
  \caption{Checkpoint correctness ($y_{\text{ckpt-corr}}$) on Qwen3.5-9B at offline checkpoints (sampled by completed length), reported as AUROC (\%) $\uparrow$ (Brier $\downarrow$). Neural probes (bottom) are 3-seed means (SD $\le 1.2$\,pp); Within is mean within-problem AUROC over problems with both correct and incorrect checkpoints (139/200 GSM8K, 344/500 MATH-500, 37/60 AIME). $\Delta$ compares unrounded means.}
  \label{tab:ch2-ckpt}
  \scriptsize
  \setlength{\tabcolsep}{2.4pt}
  \resizebox{\columnwidth}{!}{%
  \begin{tabular}{lcccc}
    \toprule
    Method (Params) & GSM8K & MATH-500 & AIME (OOD) & Within \\
    \csname @@input\endcsname figures/checkpoint_rows.tex
    \bottomrule
  \end{tabular}}
\end{table}

\begin{figure}[t]
  \centering
  \includegraphics[width=\columnwidth]{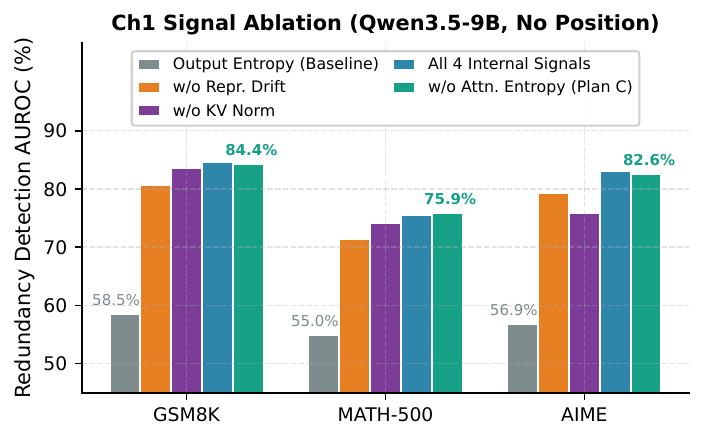}
  \caption{Channel-1 redundancy-detection signal ablation on \texttt{Qwen3.5-9B} without position features. Dropping exact attention entropy (Plan C) preserves accuracy while avoiding its $+18.0\%$--$+73.9\%$ forward latency overhead.}
  \label{fig:probe-audit}
\end{figure}

\paragraph{Zero-Perturbation and Plan C Validation.}
Across all 10 dataset splits on both \texttt{Qwen3.5-9B} and \texttt{gemma-4-E4B-it}, read-only signal extraction and post-training gated LoRA mounting achieve exact $\max|\Delta\text{logits}| = 0.0$. However, exact attention entropy adds $+18.0\%$--$+73.9\%$ latency on \texttt{Qwen3.5-9B} and $+93.4\%$--$+287.3\%$ on \texttt{gemma-4-E4B-it}. As shown in Fig.~\ref{fig:probe-audit}, position-free Channel 1 outperforms output token entropy by $+20.6$--$+26.2\,\text{pp}$ AUROC on \texttt{Qwen3.5-9B} ($84.6\%/75.5\%/83.1\%$ vs.\ $58.5\%/55.0\%/56.9\%$), and dropping attention entropy (\textbf{Plan C}) preserves virtually identical accuracy ($84.4\%/\mathbf{75.9\%}/82.6\%$, max drop $0.46\,\text{pp}$). Representation drift is the strongest single cue across architectures, while KV norm is critical on \texttt{Qwen3.5-9B} ($-7.18\,\text{pp}$ on AIME when removed). A simple logistic linear probe consistently outperforms a 3-seed MLP ($80.6\%/70.1\%/80.9\%$) and fixed rules.

\paragraph{Checkpoint correctness prediction.}
Table~\ref{tab:ch2-ckpt} compares predictors of $y_{\text{ckpt-corr}}$ on the same offline checkpoints. The single KV probe outperforms a parameter-matched MLP reading the final hidden state by 11.3--19.3 AUROC points. On AIME, the Brier score falls from 0.234 to 0.065, a 72.1\% reduction. Length and position alone rank checkpoints well within problems (95.5\% vs.\ 96.1\% for the KV probe), yet yield a much higher Brier score on AIME (0.278). Adding length to Gate~1 statistics narrows this gap (0.215). These results suggest that querying cached representations improves probability estimates beyond what reasoning progress alone provides.

\subsection{Dual-Gate Early Stopping Across Four Benchmarks}
\label{sec:exp:earlystop}

\begin{figure*}[t]
  \centering
  \includegraphics[width=0.90\textwidth]{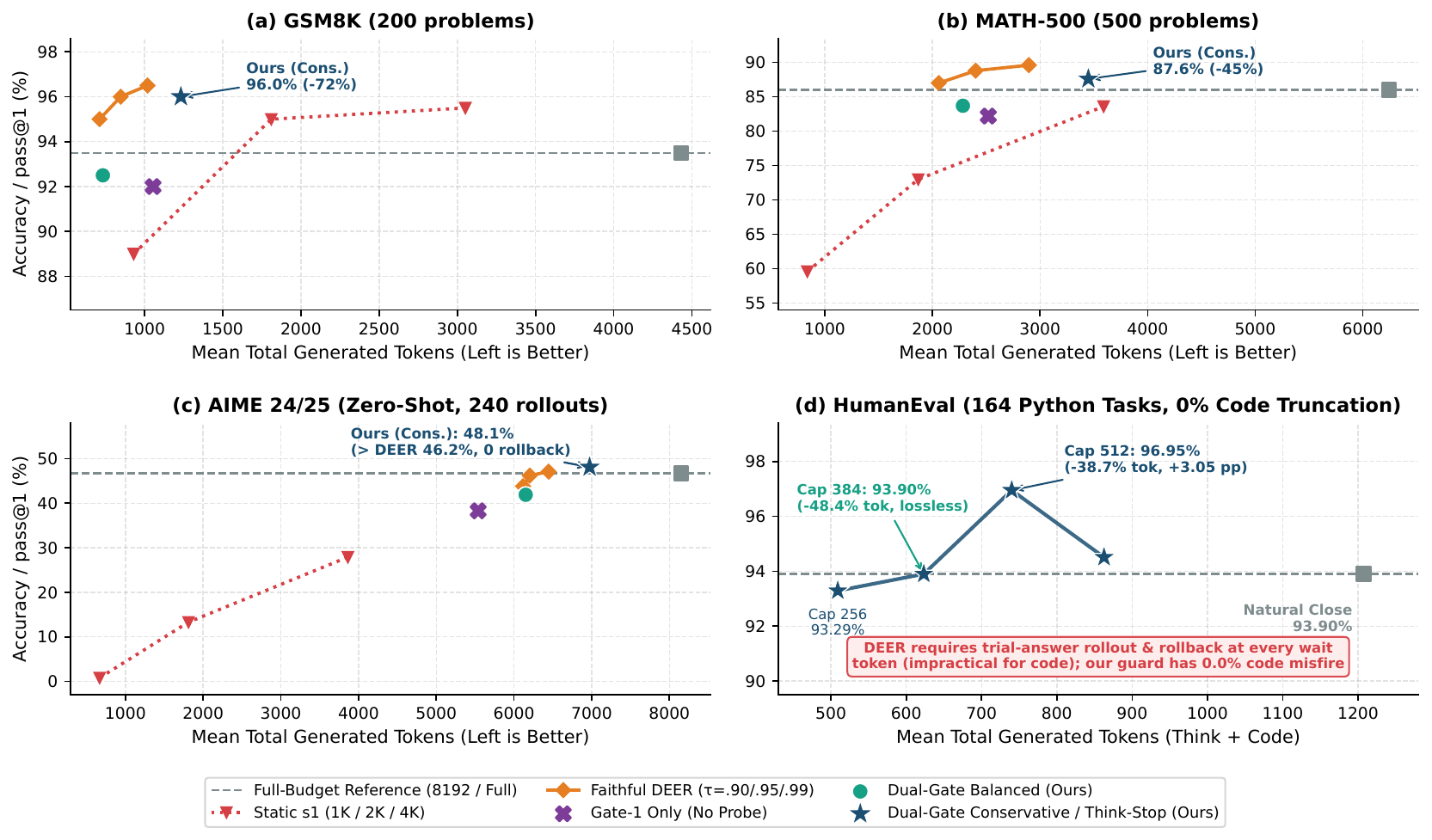}
  \caption{Accuracy / pass@1 vs.\ mean total generated tokens across GSM8K, MATH-500, zero-shot AIME, and HumanEval (\texttt{Qwen3.5-9B}).}
  \label{fig:pareto}
\end{figure*}

\begin{table*}[t]
  \centering
  \caption{Cross-benchmark early stopping on \texttt{Qwen3.5-9B} with thresholds shared across datasets. Accuracy (\% / total-token saving vs.\ 8192 Full-Budget Reference) and active verification cost. Single averages three independent probes. Gate-2 Only uses seed 42 at 0.90. Conservative uses 0.85. Calls count decisions per trace.}
  \label{tab:exp3-main}
  \footnotesize
  \setlength{\tabcolsep}{4.5pt}
  \begin{tabular}{@{}lcccc@{}}
    \toprule
    Method & GSM8K (200) & MATH-500 (500) & AIME (240 rollouts) & Active Verify Calls (Latency/Prob) \\
    \midrule
    Unclosed Raw (8K cap) & 79.5\% / 4,109 tok & 52.4\% / 5,863 tok & 3.8\% / 8,091 tok & 0 \\
    \textbf{Full-Budget Ref.\ (8192)} & \textbf{93.5\%} / 4,433 tok & \textbf{86.0\%} / 6,245 tok & \textbf{46.7\%} / 8,155 tok & 0 \\
    \midrule
    Fixed cap ($B=2048$) & 95.0\% (-59.2\%) & 73.0\% (-70.1\%) & 13.3\% (-77.8\%) & 0 \\
    Fixed cap ($B=4096$) & 95.5\% (-31.2\%) & 83.6\% (-42.5\%) & 27.9\% (-52.7\%) & 0 \\
    DEER adaptation ($\tau=0.95$) & 96.0\% (-80.9\%) & \textbf{88.8\%} (-61.5\%) & 46.2\% (-24.0\%) & 2.2 / 4.7 / \textbf{10.1} (\textbf{239--1,687\,ms}) \\
    \midrule
    Gate-1 Only (No Probe) & 92.0\% (-76.2\%) & 82.2\% (-59.7\%) & 38.3\% (-32.1\%) & 0 \\
    Gate-2 Only (Every Check) & 96.0\% (-79.2\%) & 87.2\% (-48.1\%) & 47.5\% (-18.8\%) & 2.7 / 6.7 / 11.5 (61--258\,ms) \\
    \midrule
    Dual-Gate Balanced (Single) & 92.5\% (-83.5\%) & 83.7\% (-63.5\%) & 41.9\% (-24.6\%) & 1.9 / 3.5 / 7.1 (42--158\,ms) \\
    \textbf{Dual-Gate Conservative (Single)} & \textbf{96.0\% (-72.2\%)} & \textbf{87.6\% (-44.8\%)} & \textbf{48.1\% (-14.5\%)} & \textbf{1.2 / 1.6 / 1.2 (26--36\,ms)} \\
    \textbf{Dual-Gate Conservative (3-Seed)} & \textbf{96.0\% (-72.1\%)} & \textbf{87.4\% (-43.1\%)} & \textbf{48.3\% (-13.8\%)} & 1.2 / 1.7 / 1.2 (80--113\,ms) \\
    \bottomrule
  \end{tabular}
\end{table*}

\begin{table}[t]
  \centering
  \caption{Matched scheduling ablation on \texttt{Qwen3.5-9B}. All KV schedules share the same calibrated Gate-2 verifier ($\tau_{\text{conf}}=0.85$, $L_{\min}=256$); periodic rows filter recorded positions divisible by the stride. $^\dagger$Decodes a short trial answer at each check and stops after two identical nonempty answers.}
  \label{tab:matched}
  \scriptsize
  \setlength{\tabcolsep}{2.4pt}
  \resizebox{\columnwidth}{!}{%
  \begin{tabular}{lccc}
    \toprule
    \multirow{2}{*}{Trigger Schedule} & GSM8K & MATH-500 & AIME (OOD) \\
    \cmidrule(lr){2-4}
    & \multicolumn{3}{c}{Acc.\ (\%)$\uparrow$ / Save (\%)$\uparrow$ / Checks$\downarrow$} \\
    \midrule
    Every checkpoint & 95.0 / 80.7 / 2.56 & 86.6 / 53.9 / 5.98 & 46.3 / 19.3 / 11.44 \\
    Every 256 tok & 94.5 / 72.6 / 1.79 & 87.2 / 48.1 / 3.41 & 46.7 / 16.5 / 5.90 \\
    Every 512 tok & 94.5 / 50.1 / 1.27 & 87.0 / 30.7 / 1.63 & 48.3 / 6.3 / 1.77 \\
    Every 1024 tok & 95.0 / 37.4 / 0.83 & 88.6 / 23.2 / 0.99 & 47.9 / 6.0 / 1.04 \\
    \midrule
    Answer agreement$^\dagger$ & 91.0 / 80.3 / 2.60 & 68.8 / 80.6 / 2.66 & 11.3 / 81.0 / 2.68 \\
    \midrule
    \rowcolor{teal!7}
    \textbf{DualGate (ours)} & 96.0 / 72.1 / 1.21 & 87.4 / 43.1 / 1.69 & 48.3 / 13.8 / 1.20 \\
    \bottomrule
  \end{tabular}}
\end{table}

\begin{table}[t]
  \centering
  \caption{Micro-audit of Gate-2 premature-stop interceptions (\texttt{Qwen3.5-9B}, Balanced). Precision measures how often stopping at an intercepted checkpoint would indeed be wrong; Recovery measures how often continuing yields the correct final answer.}
  \label{tab:interception}
  \scriptsize
  \setlength{\tabcolsep}{2.6pt}
  \resizebox{\columnwidth}{!}{%
  \begin{tabular}{@{}lcccc@{}}
    \toprule
    Benchmark & Intercepts & Truly Wrong (Prec.) & Wrong Trajs & Recovered (Rate) \\
    \midrule
    GSM8K & 189 & 113 (\textbf{59.8\%}) & 71 & \textbf{63 (88.7\%)} \\
    MATH-500 & 1,317 & 732 (\textbf{55.6\%}) & 213 & \textbf{161 (75.6\%)} \\
    AIME (OOD) & 1,593 & \textbf{1,503 (94.4\%)} & 224 & \textbf{87 (38.8\%)} \\
    \bottomrule
  \end{tabular}}
\end{table}

\begin{figure*}[t]
  \centering
  \includegraphics[width=0.90\textwidth]{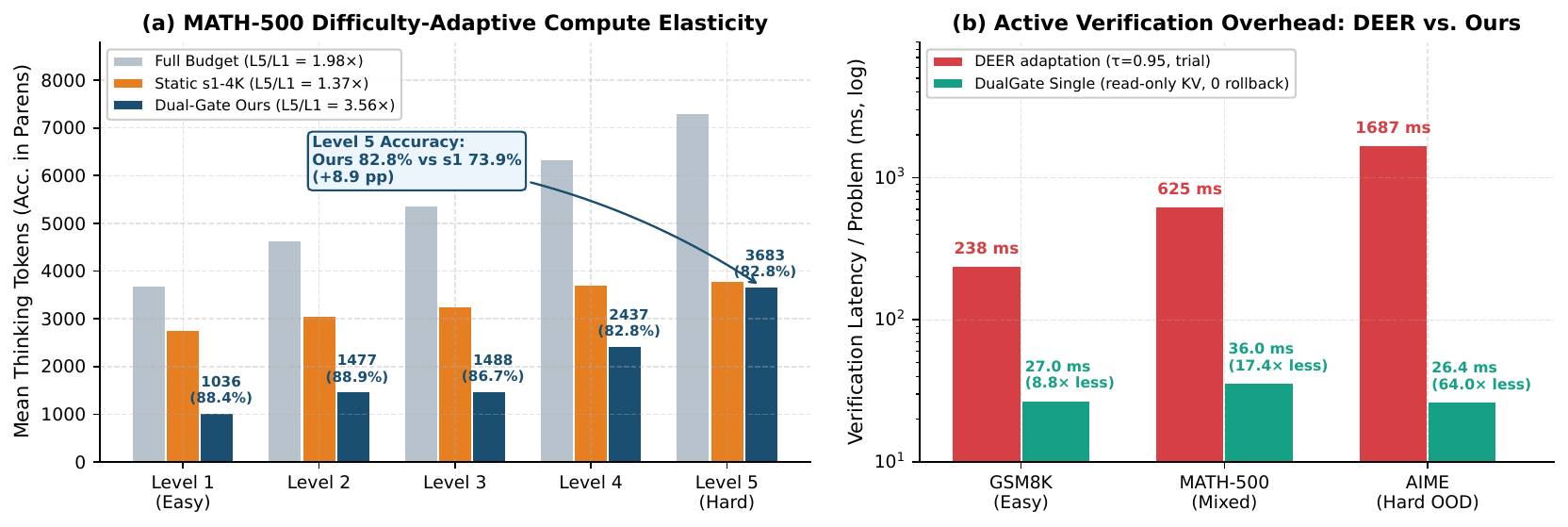}
  \caption{(a) MATH-500 L1--L5 difficulty-adaptive compute elasticity ($3.56\times$); (b) Estimated verification overhead vs.\ the DEER adaptation.}
  \label{fig:elasticity}
\end{figure*}

Table~\ref{tab:exp3-main} and Fig.~\ref{fig:pareto} compare policies with settings held fixed across benchmarks.
\begin{itemize}
  \item \textbf{Paired outcomes.} For the conservative ensemble, paired 95\% intervals for accuracy change are $[-0.5,5.5]$, $[-0.8,4.0]$ and $[0.4,3.3]$ pp. Gains/losses are 7/2, 21/14 and 4/0 traces. The last comparison spans only 60 roots. Intervals refer to the ensemble. MATH levels 1 and 4 lose two and one correct answers respectively, despite a positive pooled change.
  \item \textbf{Matched scheduling.} At the same ensemble threshold of 0.85, selective checks reduce calls by 52.9/71.7/89.5\% versus every eligible checkpoint, sacrificing 8.5/10.8/5.4 points of token savings. Among recorded positions divisible by 512, verification matches AIME accuracy but saves only 6.3\%. Stopping after two identical nonempty trial answers yields only 11.3\% accuracy. See Table~\ref{tab:matched}.
  \item \textbf{DEER sensitivity \& interception audit.} At 0.99, DEER achieves 96.5/89.6/47.1\% with 77.0/53.6/21.0\% savings, beating the ensemble on both metrics on the first two tasks. On AIME it makes 10.51 trials per trace. Our probe avoids decoding trials (Fig.~\ref{fig:elasticity}b), while scaling compute $3.56\times$ from MATH L1 to L5 (Fig.~\ref{fig:elasticity}a). Batched trial times and per-query latency estimates do not establish an end-to-end speed advantage over DEER. Under the Balanced policy, Gate-2 interceptions catch truly wrong premature stops with 55.6\%--94.4\% precision and recover 38.8\%--88.7\% of wrong trajectories (Table~\ref{tab:interception}).
  \item \textbf{Transfer.} On HumanEval, the thinking-zone guard prevents code-zone exits. Observed pass@1 ranges from 93.90\% to 96.95\% against 93.90\% for full reasoning, with 38.7\%--48.4\% token savings. We did not run DEER on code.
\end{itemize}

\subsection{Holdout Confirmation, Live Serving, and Speculative Synergy}

\begin{table}[t]
  \centering
  \caption{Confirmative holdout on 300 untouched GSM8K problems (frozen weights and thresholds; 0 overlap). $\Delta$ is paired accuracy change vs.\ Full-Budget Reference (pp, with 95\% bootstrap CI); Probe/prob is estimated mean verification latency per problem.}
  \label{tab:holdout}
  \scriptsize
  \setlength{\tabcolsep}{2.4pt}
  \resizebox{\columnwidth}{!}{%
  \begin{tabular}{lcccc}
    \toprule
    Frozen Policy & Acc.\ (\%)$\uparrow$ & $\Delta$ vs.\ Ref (pp) & Tokens (Save) & Probe/prob \\
    \midrule
    Full-Budget Ref.\ (8192) & 93.7 & --- & 4,994 (0\%) & 0\,ms \\
    \midrule
    \multicolumn{5}{l}{\textit{Conservative regime ($\tau_{\text{red}}=0.70$, $\tau_{\text{conf}}=0.85$)}} \\
    Gate-1 Only (No Probe) & 92.0 & $-1.7$ [$-4.3, +1.0$] & 1,117 ($-77.6\%$) & 0\,ms \\
    \rowcolor{teal!7}
    \textbf{DualGate (Single, 3-seed avg)} & \textbf{94.4} & $+0.8$ & 1,265 ($-74.7\%$) & 26.1\,ms \\
    \rowcolor{teal!7}
    \textbf{DualGate (3-Seed Ens.)} & \textbf{94.7} & $+1.0$ [$-0.7, +2.7$] & 1,305 ($-73.9\%$) & 80.4\,ms \\
    \midrule
    \multicolumn{5}{l}{\textit{Balanced regime (aggressive early stop)}} \\
    Gate-1 Only (No Probe) & 60.3 & $-33.3$ [$-39.3, -27.3$] & 405 ($-91.9\%$) & 0\,ms \\
    \rowcolor{teal!7}
    \textbf{DualGate (3-Seed Ens.)} & \textbf{93.7} & $0.0$ [$-2.7, +2.7$] & 715 ($-85.7\%$) & 135.8\,ms \\
    \bottomrule
  \end{tabular}}
\end{table}

\paragraph{Confirmative Holdout.}
On the untouched 300-problem holdout set (Table~\ref{tab:holdout}), Channel 2 achieves $91.4\%$ AUROC without retraining, zero fail-closed faults occur, Conservative DualGate replicates $94.4\%$ / $94.7\%$ accuracy ($-74.7\%$ tokens, $26.1\,\text{ms}$/prob), and Balanced DualGate achieves $0.0\,\text{pp}$ delta at $-85.7\%$ tokens (rescuing $+100/-0$ problems over Gate-1 Only).

\paragraph{Live Online Closed-Loop and Speculative Synergy.}
Live and offline Gate-2 decisions agree on 12/12 prefixes (maximum logit difference 0.0280). The altered-suffix test also changes the execution path from incremental decoding to full prefill. Its maximum difference of 0.0968 precludes a claim of exact suffix invariance.

On 16 paired problems with a 2K cap ($T=0.6$ during thinking), the live loop yields $1.59\times$ speedup (Table~\ref{tab:online-synergy}; 95\% interval $1.35$--$1.90\times$, 10,000 paired bootstrap draws stratified by dataset). Three answers improve and none regress. The sample is small and full reasoning always runs first. Timed Gate 1 and Gate 2 operations account for 0.080\% and 0.057\% of online wall time respectively, excluding hook overhead outside these timers. Token counts include the three injected tokens at budget closure.

In unified vLLM 2$\times$2 synergy tests with lossless Native MTP ($K=4$), DualGate + MTP achieves $2.32\times$--$2.86\times$ joint speedup (multiplicative synergy $\eta=S_{\text{joint}}/(S_{\text{DG}}S_{\text{MTP}})=0.98$--$1.19$ at 2K; releasing $51.9\%$ total token compute at 4K while MTP compresses unstopped stragglers). Adding our divergence-budgeted relaxed verification on \texttt{Qwen3.5-9B + MTP ($K=8$)} repairs pure Margin relaxation's closure collapse (GSM8K $66.0\% \to 75.5\%$, MATH-500 $39.6\% \to 44.6\%$, HumanEval length $1.063\times \to 0.941\times$) and reaches \textbf{$3.57\times$} speedup on GSM8K ($95.0\%$ acc.) and $2.45\times$--$2.87\times$ on full MATH-500 (the $2.66\times$ row loses 8.8 pp in accuracy). On the 366 L1--L4 problems, accuracy is $83.6\%$ vs.\ $83.9\%$ lossless EC, $-0.3\,\text{pp}$; L5 remains challenging. Cross-architecture evaluation on \texttt{Qwen3-8B + EAGLE-3} confirms consistent though smaller MAT gains ($1.23\times$--$1.37\times$ joint speedup) due to larger external draft-head mismatch.

\subsection{Ablations and Failure Boundaries}
\begin{enumerate}
  \item \textbf{Anchor Layer Depth}: Fitting Channel 1 on shallow vs.\ deep anchor layers shows a monotonic rise (GSM8K $68.5\% \to 79.5\%$, MATH-500 $63.0\% \to 69.6\%$, \texttt{gemma-4} AIME $50.0\% \to 72.1\%$), confirming that monitoring $\sim 1/8$ mid-to-deep anchor layers suffices.
  \item \textbf{Position-Feature Removal}: Although adding token position inflates offline single-point AUROC, replay suggests position-free Plan C strictly dominates position-augmented Channel 1 (GSM8K $96.0\%$ at $-59\%$ vs.\ $95.0\%$ at $-41\%$; MATH-500 $85.4\%$ at $-49\%$ vs.\ $-38\%$) by eliminating length bias.
  \item \textbf{Checkpoint Granularity}: Comparing triggers on retained checkpoints (Balanced, single model) shows \texttt{paragraph\_boundary} cuts AIME probe calls by $56\%$ ($6.83 \to 2.98$, $66.7\,\text{ms}$) at $-82.2\%/-62.0\%/-24.8\%$ tokens, while \texttt{fixed\_stride\_256} yields peak accuracy ($93.5\%/84.8\%/45.0\%$) and aligns naturally with paged KV blocks.
  \item \textbf{Compact-Thinking Negative Control \& Limitations}: On \texttt{gemma-4-E4B-it} (short $551$-token traces), calibration guardrails automatically converge to conservative zero-drop operating points ($85.5\%$ GSM8K, $84.8\%$ MATH-500). Honest limitations include training a lightweight ($1.99\text{M}$) model-specific Channel 2 LoRA per base model and relying on explicit thinking delimiters (\texttt{</think>}) for zero-rollback injection.
\end{enumerate}

\newpage
\begin{table}[t]
  \centering
  \caption{End-to-end wall-clock serving on \texttt{Qwen3.5-9B}. Each block states its baseline: live online KV-reuse vs.\ full reasoning (top); vLLM replay and lossless MTP ($K=4$) vs.\ plain vLLM (middle); constrained relaxed MTP ($K=8$) + early stop vs.\ lossless MTP $K=8$ (bottom). Parentheses show solved count or accuracy (\%). $^\dagger$MATH drops 8.8\,pp (mainly L5).}
  \label{tab:online-synergy}
  \scriptsize
  \setlength{\tabcolsep}{2.4pt}
  \resizebox{\columnwidth}{!}{%
  \begin{tabular}{lcccc}
    \toprule
    Benchmark / Setting & Baseline & DualGate & Tok.\ Save$\uparrow$ & Speedup$\uparrow$ \\
    \midrule
    \multicolumn{5}{l}{\textit{Live closed-loop serving (2K cap; vs.\ full reasoning)}} \\
    GSM8K (8 probs) & 675.7\,s (6/8) & 310.3\,s (8/8) & 57.6\% & 2.18$\times$ \\
    MATH (8 probs) & 848.1\,s (2/8) & 647.0\,s (3/8) & 28.6\% & 1.31$\times$ \\
    \rowcolor{teal!7}
    \textbf{Total (16 paired)} & 1,523.7\,s (8/16) & \textbf{957.3\,s (11/16)} & \textbf{41.5\%} & \textbf{1.59$\times$} \\
    \midrule
    \multicolumn{5}{l}{\textit{vLLM serving \& lossless MTP ($K=4$; vs.\ plain vLLM)}} \\
    MATH replay (100, no MTP) & 787.5\,s & 359.0\,s & 48.6\% & 2.19$\times$ \\
    GSM8K (32, 2K) + MTP & 109.7\,s & 38.3\,s & 38.2\% & 2.86$\times$ \\
    MATH (32, 2K) + MTP & 99.4\,s & 42.9\,s & 16.9\% & 2.32$\times$ \\
    GSM8K (16, 4K) + MTP & 194.1\,s & 69.3\,s & 51.9\% & 2.80$\times$ \\
    \midrule
    \multicolumn{5}{l}{\textit{Relaxed MTP ($K=8$) + early stop (vs.\ lossless MTP $K=8$)}} \\
    GSM8K (200, 4K) & 871.1\,s (94.0\%) & 243.7\,s (95.0\%) & 49.8\% & \textbf{3.57$\times$} \\
    MATH-500 (500, 5K) & 3,420\,s (81.2\%) & 1,284\,s (72.4\%$^\dagger$) & 38.0\% & 2.66$\times$ \\
    \bottomrule
  \end{tabular}}
\end{table}

\section{Conclusion}

DualGate schedules read-only KV checks without trial decoding. Replay supports its use when verification is costly, while DEER remains competitive on token count. Establishing the same trade-off online requires larger paired tests on a prefix-defined schedule.

\ifwithappendix
\section*{Ethical Statement}
This work studies inference efficiency on public mathematical and programming benchmarks with no human subjects or private data.

\section*{Use of AI}
AI assistance contributed to literature review, scripting, analysis, and text editing; the authors reviewed and verified all code, analyses, and claims against raw experimental logs.

\clearpage
\else
\clearpage
\section*{Ethical Statement}
This work studies inference efficiency on public mathematical and programming benchmarks with no human subjects or private data.

\section*{Use of AI}
AI assistance contributed to literature review, scripting, analysis, and text editing; the authors reviewed and verified all code, analyses, and claims against raw experimental logs.
\fi

\bibliographystyle{named}
\bibliography{refs}

\begin{thebibliography}{}

\bibitem[\protect\citeauthoryear{Afzal \bgroup \em et al.\egroup
  }{2025}]{afzal2025knowing}
Anum Afzal, Florian Matthes, Gal Chechik, and Yftah Ziser.
\newblock Knowing before saying: {LLM} representations encode information about
  chain-of-thought success before completion.
\newblock arXiv preprint arXiv:2505.24362, 2025.

\bibitem[\protect\citeauthoryear{Chen \bgroup \em et al.\egroup
  }{2024}]{chen2024overthinking}
Xingyu Chen, Jiahao Xu, Tian Liang, Zhiwei He, Jianhui Pang, Dian Yu, Linfeng
  Song, Qiuzhi Liu, Mengfei Zhou, Zhuosheng Zhang, Zhaopeng Tu, Haitao Mi, Dong
  Yu, and Rui Wang.
\newblock Do {NOT} think that much for 2+3=? on the overthinking of o1-like
  {LLMs}.
\newblock arXiv preprint arXiv:2412.21187, 2024.

\bibitem[\protect\citeauthoryear{Chen \bgroup \em et al.\egroup
  }{2025}]{chen2025seal}
Runjin Chen, Zhenyu Zhang, Junyuan Hong, Souvik Kundu, and Zhangyang Wang.
\newblock {SEAL}: Steerable reasoning calibration of large language models for
  free.
\newblock arXiv preprint arXiv:2504.07986, 2025.

\bibitem[\protect\citeauthoryear{Dong \bgroup \em et al.\egroup
  }{2026}]{dong2026learnstop}
Zhe Dong, Fang Qin, and Manish Shah.
\newblock When does learning to stop help? a cost-aware study of early exits in
  reasoning models.
\newblock arXiv preprint arXiv:2606.30852, 2026.

\bibitem[\protect\citeauthoryear{Leviathan \bgroup \em et al.\egroup
  }{2023}]{leviathan2023speculative}
Yaniv Leviathan, Matan Kalman, and Yossi Matias.
\newblock Fast inference from transformers via speculative decoding.
\newblock In {\em Proceedings of the 40th International Conference on Machine
  Learning (ICML)}, pages 19274--19286, 2023.

\bibitem[\protect\citeauthoryear{Li and Zhu}{2026}]{li2026hsrm}
Xianzhi Li and Xiaodan Zhu.
\newblock {HSRM}: Hidden-state reward models for test-time verification.
\newblock arXiv preprint arXiv:2608.30841, 2026.

\bibitem[\protect\citeauthoryear{Li \bgroup \em et al.\egroup
  }{2025}]{li2025eagle3}
Yuhui Li, Fangyun Wei, Chao Zhang, and Hongyang Zhang.
\newblock {EAGLE-3}: Scaling up inference acceleration of large language models
  via training-time test.
\newblock In {\em Advances in Neural Information Processing Systems (NeurIPS)},
  2025.

\bibitem[\protect\citeauthoryear{Min \bgroup \em et al.\egroup
  }{2026}]{min2026semantic}
Dehai Min, Giovanni Vaccarino, Huiyi Chen, Yongliang Wu, Gal Yona, and
  Lu~Cheng.
\newblock Stop when reasoning converges: Semantic-preserving early exit for
  reasoning models.
\newblock arXiv preprint arXiv:2605.17672, 2026.

\bibitem[\protect\citeauthoryear{Muennighoff \bgroup \em et al.\egroup
  }{2025}]{muennighoff2025s1}
Niklas Muennighoff, Zitong Yang, Weijia Shi, Xiang~Lisa Li, Li~Fei-Fei,
  Hannaneh Hajishirzi, Luke Zettlemoyer, Percy Liang, Emmanuel Cand{\`e}s, and
  Tatsunori Hashimoto.
\newblock s1: Simple test-time scaling.
\newblock arXiv preprint arXiv:2501.19393, 2025.

\bibitem[\protect\citeauthoryear{Pan \bgroup \em et al.\egroup
  }{2025}]{pan2025specreason}
Rui Pan, Yinwei Dai, Zhihao Zhang, Gabriele Oliaro, Zhihao Jia, and Ravi
  Netravali.
\newblock {SpecReason}: Fast and accurate inference-time compute via
  speculative reasoning.
\newblock In {\em Advances in Neural Information Processing Systems (NeurIPS)},
  2025.

\bibitem[\protect\citeauthoryear{Patel \bgroup \em et al.\egroup
  }{2021}]{patel2021svamp}
Arkil Patel, Satwik Bhattamishra, and Navin Goyal.
\newblock Are {NLP} models really able to solve simple math word problems?
\newblock In {\em Proceedings of NAACL-HLT}, 2021.

\bibitem[\protect\citeauthoryear{Piotrowski \bgroup \em et al.\egroup
  }{2025}]{piotrowski2025lilave}
Bartosz Piotrowski, Witold Drzewakowski, Konrad Staniszewski, and Piotr
  Mi{\l}o{\'s}.
\newblock Lightweight latent verifiers for efficient meta-generation
  strategies.
\newblock arXiv preprint arXiv:2504.16760, 2025.

\bibitem[\protect\citeauthoryear{Sun \bgroup \em et al.\egroup
  }{2025}]{sun2025refrain}
Ren-Liang Sun, Wei Cheng, Dawei Li, Hai-Feng Chen, and Wei Wang.
\newblock Stop when enough: Adaptive early-stopping for chain-of-thought
  reasoning.
\newblock arXiv preprint arXiv:2510.10103, 2025.

\bibitem[\protect\citeauthoryear{Suzgun \bgroup \em et al.\egroup
  }{2022}]{suzgun2022bbh}
Mirac Suzgun, Nathan Scales, Nathanael Sch{\"a}rli, Sebastian Gehrmann, Yi~Tay,
  Hyung~Won Chung, Aakanksha Chowdhery, Quoc~V. Le, Ed~H. Chi, Denny Zhou, and
  Jason Wei.
\newblock Challenging {BIG-Bench} tasks and whether chain-of-thought can solve
  them.
\newblock arXiv preprint arXiv:2210.09261, 2022.

\bibitem[\protect\citeauthoryear{Urb{\'a}n \bgroup \em et al.\egroup
  }{2026}]{urban2026adaptivespec}
Oszk{\'a}r Urb{\'a}n, Young~D. Kwon, Stylianos~I. Venieris, and Cecilia
  Mascolo.
\newblock Margins, not windows: Training-free per-step lossy speculative
  decoding.
\newblock arXiv preprint arXiv:2609.02897, 2026.

\bibitem[\protect\citeauthoryear{Wang \bgroup \em et al.\egroup
  }{2026}]{wang2026lengthinflation}
Chiatzen Wang, Bill Xu, Haochen Gu, and Hongyang Zhang.
\newblock Acceptance is not speed: Length inflation in training-free lossy
  speculative decoding.
\newblock arXiv preprint arXiv:2610.23818, 2026.

\bibitem[\protect\citeauthoryear{Wei \bgroup \em et al.\egroup
  }{2025}]{wei2025stopspinning}
Zihao Wei, Liang Pang, Jiahao Liu, Jingcheng Deng, Shicheng Xu, Zenghao Duan,
  Jingang Wang, Fei Sun, Xunliang Cai, Huawei Shen, and Xueqi Cheng.
\newblock Stop spinning wheels: Mitigating {LLM} overthinking via mining
  patterns for early reasoning exit.
\newblock arXiv preprint arXiv:2508.17627, 2025.

\bibitem[\protect\citeauthoryear{Xing \bgroup \em et al.\egroup
  }{2026}]{xing2026beyondspeedup}
Zeyu Xing, Xing Li, Huiling Zhen, Mingxuan Yuan, and Sinno~Jialin Pan.
\newblock Beyond speedup -- utilizing {KV} cache for sampling and reasoning.
\newblock In {\em International Conference on Learning Representations (ICLR)},
  2026.

\bibitem[\protect\citeauthoryear{Yang \bgroup \em et al.\egroup
  }{2025a}]{yang2025deer}
Chenxu Yang, Qingyi Si, Yongjie Duan, Zheliang Zhu, Chenyu Zhu, Qiaowei Li,
  Minghui Chen, Zheng Lin, and Weiping Wang.
\newblock Dynamic early exit in reasoning models.
\newblock arXiv preprint arXiv:2504.15895, 2025.

\bibitem[\protect\citeauthoryear{Yang \bgroup \em et al.\egroup
  }{2025b}]{yang2025gateddeltanet}
Songlin Yang, Jan Kautz, and Ali Hatamizadeh.
\newblock Gated delta networks: Improving {Mamba2} with delta rule.
\newblock In {\em International Conference on Learning Representations (ICLR)},
  2025.

\bibitem[\protect\citeauthoryear{Zhang \bgroup \em et al.\egroup
  }{2025}]{zhang2025reasoningknow}
Anqi Zhang, Yulin Chen, Jane Pan, Chen Zhao, Aurojit Panda, Jinyang Li, and
  He~He.
\newblock Reasoning models know when they're right: Probing hidden states for
  self-verification.
\newblock In {\em Conference on Language Modeling (COLM)}, 2025.

\bibitem[\protect\citeauthoryear{Zhuang \bgroup \em et al.\egroup
  }{2026}]{zhuang2026otv}
Zhan Zhuang, Xiequn Wang, Zebin Chen, Feiyang Ye, Ying Wei, Kede Ma, and
  Yu~Zhang.
\newblock One-token verification for reasoning correctness estimation.
\newblock arXiv preprint arXiv:2603.01025, 2026.

\end{thebibliography}

\ifwithappendix
\clearpage
\appendix
\section{How much does scheduling contribute?}
\label{app:matched}

\paragraph{DEER implementation.}
Our adaptation uses prefix reflection cues at stored positions and scores decoded trial answers by geometric mean token probability through the closing brace. We charge each trial its generated tokens plus eight for formatting. The archived DEER script imputes 16 answer tokens for unclosed reference traces, whereas the KV audit uses recorded completion length plus eight. We retain the original denominators. Threshold sweeps are descriptive and were not used to tune DualGate.

\paragraph{Controls.}
We replay 940 traces on 760 roots. All KV schedules average the same three calibrated probabilities and stop at 0.85, with a 256-token minimum and mandatory closure at the cap. DualGate requires two consecutive scores of at least 0.70, resetting after a rejection. Periodic policies intersect recorded positions with multiples of the specified period. On AIME, for example, 231 traces have a checkpoint at 640. Sparse intersections yield an unusually low call count at period 2048 (0.05 checks on AIME; omitted from Table~\ref{tab:matched}). These rows cannot predict the performance of a dense online grid.

\paragraph{When is a check worth its cost?}
At period 512 on AIME, both methods get the same traces correct. DualGate saves an additional 7.6 percentage points of tokens and uses fewer checks. On MATH-500, period 1024 yields the highest observed accuracy, at a cost of nearly 20 points of savings relative to DualGate. For period 512 minus DualGate, paired 95\% bootstrap intervals for accuracy change are $[-4,1]$, $[-1.8,0.8]$ and $[0,0]$ pp. These comparisons are exploratory. A zero-width empirical interval simply reflects identical observed outcomes.

\paragraph{Answer agreement.}
A separate control stops on the second consecutive identical nonempty extracted answer. It charges all rejected completion lengths plus eight formatting tokens each, reusing the accepted trial. At the cap it uses the recorded completion. The AIME deficit relative to DualGate is 37.1 pp (paired 95\% interval for agreement minus DualGate $[-46.7,-27.5]$). Frequent agreement can coexist with low accuracy.

\begin{table}[ht]
\centering
\caption{Conservative ensemble by subgroup. Counts refer to trajectories. Each AIME year contains 30 roots sampled four times.}
\label{tab:subgroups}
\small
\begin{tabular}{lrrrrr}
\toprule
Group & $n$ & Ref. correct & Ours & $+/-$ & Saved \\
\midrule
MATH L1 &43&40&38&0/2&64.3\%\\
L2&90&79&81&5/3&50.7\%\\
L3&105&93&97&5/1&51.7\%\\
L4&128&108&107&5/6&42.7\%\\
L5&134&110&114&6/2&30.9\%\\
AIME 2024&120&63&65&2/0&15.7\%\\
AIME 2025&120&49&51&2/0&11.9\%\\
\bottomrule
\end{tabular}
\end{table}
\paragraph{Heterogeneity.}
The net gain of seven MATH answers masks losses on levels 1 and 4 (Table~\ref{tab:subgroups}). Both AIME years contribute two gains. The pooled criterion gives no guarantee for a particular difficulty or year.

\section{Additional evaluation data}
We prepared SVAMP~\cite{patel2021svamp} for word-problem variations and two BIG-Bench Hard tasks~\cite{suzgun2022bbh} for signed arithmetic and category counting. Table~\ref{tab:extra-data} describes data only. Model performance remains unmeasured.

\begin{table}[ht]
\centering
\caption{New evaluation pools. Mode is the frequency of the most common gold answer.}
\label{tab:extra-data}
\small
\begin{tabular}{@{}lrrr@{}}
\toprule
Pool & Roots & Distinct answers & Mode\\
\midrule
SVAMP &1000&273&7.7\%\\
Multistep Arithmetic Two &250&185&1.6\%\\
Object Counting &250&17&10.4\%\\
\bottomrule
\end{tabular}
\end{table}
Case folding and whitespace normalization find no exact duplicate among these 1,500 questions or against 1,724 prior stems. This does not test template similarity or pretraining exposure. Exact rational evaluation agrees with all 250 arithmetic targets and 999 SVAMP equations. For SVAMP item \texttt{chal-680}, $(4-2)+3=5$ conflicts with label 1. We preserve the official label and define a separate exclusion analysis. Counting labels were checked for numeric format only. The small answer space motivates tracking wrong agreements separately from correct exits.

\section{Overthinking Audit and Complete Channel-1 Signal Ablation}
\label{app:signals}

\begin{figure*}[t]
  \centering
  \includegraphics[width=0.92\textwidth]{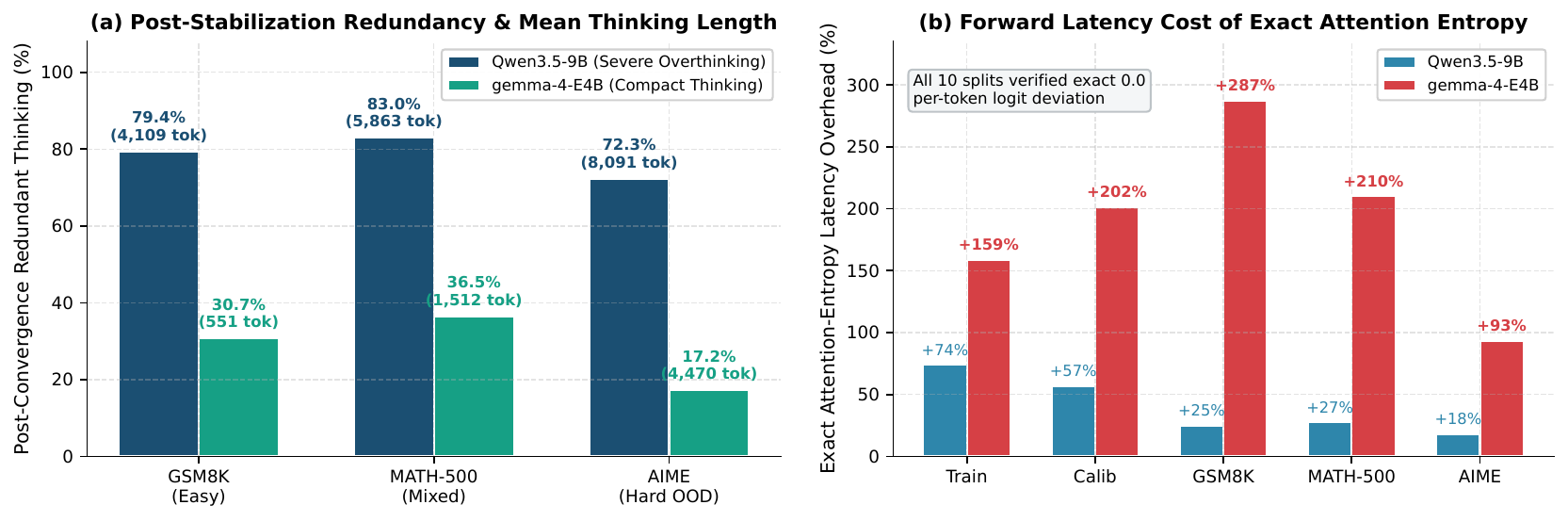}
  \caption{Dual-model overthinking characterization and exact attention-entropy forward latency penalty across all splits.}
  \label{fig:app-overthinking}
\end{figure*}

Figure~\ref{fig:app-overthinking} and Table~\ref{tab:app-rollouts} document the dual-model overthinking statistics and zero-perturbation audit across \texttt{Qwen3.5-9B} (severe overthinking regime) and \texttt{gemma-4-E4B-it} (compact-thinking negative-condition control). Across all 10 splits (including Train and Calibration), read-only signal capture incurs exact $0.0$ per-token logit deviation, while computing exact attention entropy slows forward passes by $+18.0\%$--$+287.3\%$. Table~\ref{tab:app-ch1-full} reports the complete leave-one-out Channel-1 signal ablation across both model families, confirming that Plan C (omitting attention entropy) preserves full accuracy on \texttt{Qwen3.5-9B} and that a minimal logistic linear model outperforms a 3-seed MLP and training-free rules across all six benchmark-model pairs.

\begin{table}[ht]
  \centering
  \caption{Long-thinking rollout statistics and read-only zero-perturbation audit across three math benchmarks.}
  \label{tab:app-rollouts}
  \scriptsize
  \setlength{\tabcolsep}{2.4pt}
  \resizebox{\columnwidth}{!}{%
  \begin{tabular}{@{}llccccc@{}}
    \toprule
    Base Model & Benchmark & Rollouts (Close\%) & Mean Think & Redundant\% & Ckpts & Max $|\Delta\ell|$ \\
    \midrule
    \multirow{3}{*}{\texttt{Qwen3.5-9B}}
      & GSM8K & 200 (84.0\%) & 4,108.7 & 79.4\% & 2,804 & \textbf{0.0} \\
      & MATH-500 & 500 (60.4\%) & 5,862.7 & 83.0\% & 7,656 & \textbf{0.0} \\
      & AIME & 240 (5.4\%) & 8,090.7 & 72.3\% & 3,840 & \textbf{0.0} \\
    \midrule
    \multirow{3}{*}{\texttt{gemma-4-E4B}}
      & GSM8K & 200 (100.0\%) & 551.0 & 30.7\% & 959 & \textbf{0.0} \\
      & MATH-500 & 500 (99.0\%) & 1,511.5 & 36.5\% & 4,651 & \textbf{0.0} \\
      & AIME & 240 (87.5\%) & 4,469.5 & 17.2\% & 3,743 & \textbf{0.0} \\
    \bottomrule
  \end{tabular}}
\end{table}

\begin{table}[ht]
  \centering
  \caption{Complete Channel-1 redundancy-prediction leave-one-out ablation (overall test AUROC in \%, position-free except last row).}
  \label{tab:app-ch1-full}
  \scriptsize
  \setlength{\tabcolsep}{2.4pt}
  \resizebox{\columnwidth}{!}{%
  \begin{tabular}{@{}lcccccc@{}}
    \toprule
    \multirow{2}{*}{Feature Set / Baseline} & \multicolumn{3}{c}{\texttt{Qwen3.5-9B}} & \multicolumn{3}{c}{\texttt{gemma-4-E4B-it}} \\
    \cmidrule(lr){2-4}\cmidrule(lr){5-7}
     & GSM8K & MATH & AIME & GSM8K & MATH & AIME \\
    \midrule
    Training-Free Fixed Rule & 39.0 & 40.5 & 50.1 & 40.4 & 45.2 & 46.2 \\
    Output Token Entropy Only & 58.5 & 55.0 & 56.9 & 58.5 & 57.8 & 58.3 \\
    Shallow MLP (3-Seed) & 80.6 & 70.1 & 80.9 & 80.2 & 70.0 & 75.0 \\
    \midrule
    \textbf{All 4 Internal Signals (Linear)} & \textbf{84.6} & 75.5 & \textbf{83.1} & \textbf{80.1} & \textbf{70.7} & \textbf{76.2} \\
    \quad w/o Attn.\ Entropy (\textbf{Plan C}) & 84.4 & \textbf{75.9} & 82.6 & 79.4 & 68.7 & 72.0 \\
    \quad w/o Representation Drift & 80.6 & 71.4 & 79.3 & 74.0 & 65.1 & 66.3 \\
    \quad w/o KV Norm & 83.7 & 74.2 & 75.9 & 80.3 & 70.6 & 76.8 \\
    \quad w/o Cache Similarity & 84.9 & 75.1 & 82.6 & 79.2 & 70.5 & 75.9 \\
    \midrule
    Plan C + Token Position (Offline) & \textbf{92.8} & \textbf{86.2} & \textbf{99.7}$^\dagger$ & \textbf{82.1} & 78.8 & 88.3 \\
    \bottomrule
  \end{tabular}}
  \par\vspace{2pt}
  {\scriptsize $^\dagger$Confounded by 94.6\% 8K truncation on AIME; replay (Sec.~4.5) suggests position-free Plan C strictly dominates.}
\end{table}

\section{Constrained Relaxed Speculative Verification and Cross-Architecture Evaluation}
\label{app:spec}

Algorithm~\ref{alg:spec} details the zero-extra-forward constrained relaxed speculative verification loop mounted directly on vLLM's sampler verification interface. Figures~\ref{fig:app-exp2-main}--\ref{fig:app-exp2-cross} and Tables~\ref{tab:app-exp2-q35}--\ref{tab:app-exp2-q3} present the complete 7-strategy control-variable ablation across GSM8K, full MATH-500, HumanEval, and AIME on both \texttt{Qwen3.5-9B + Native MTP ($K=8$)} and \texttt{Qwen3-8B + External EAGLE-3 ($K=7$)} (fixed margin threshold $\kappa=0.20$, divergence budget $B_{\max}=2.5$, decay $\gamma=0.70$).

\begin{algorithm}[ht]
\caption{Constrained Relaxed Speculative Verification with Anti-Inflation Guards}
\label{alg:spec}
\footnotesize
\begin{algorithmic}[1]
\Require Speculative round $r$, target model $\mathcal{M}$, draft head (MTP / EAGLE-3), draft length $K$, margin $\kappa$, budget $B_{\max}$, decay $\gamma$, guard sets $(\mathcal{V}_{\text{close}}, \mathcal{V}_{\text{refl}})$, accumulated divergence $D_{\text{acc}}$
\State Draft $K$ tokens $(d_1,\dots,d_K)$ and run single parallel target verification on $\mathcal{M}$
\State Compute per-position target margins $m_j = p_{\text{target}}(d_j)/p_{\text{target}}(\text{top}_1^{(j)})$; set $\mathcal{Y}_r\gets[\,]$, $\text{all\_acc}\gets\text{True}$
\For{$j = 1$ \textbf{to} $K$}
  \If{$\text{LosslessAccept}(d_j)$}
    \State Append $d_j$ to $\mathcal{Y}_r$; recover budget $D_{\text{acc}} \gets \gamma D_{\text{acc}}$
  \Else
    \State $\delta_j \gets -\log(\max(m_j,\varepsilon))$; evaluate $\text{GuardHit}(j)$ on $(\mathcal{V}_{\text{close}}, \mathcal{V}_{\text{refl}})$
    \If{$m_j \ge \kappa$ \textbf{and} $\neg\text{GuardHit}(j)$ \textbf{and} $D_{\text{acc}}+\delta_j \le B_{\max}$}
      \State Relax-accept $d_j$ into $\mathcal{Y}_r$; update $D_{\text{acc}} \gets D_{\text{acc}} + \delta_j$
    \Else
      \State Sample correction token from target residual distribution into $\mathcal{Y}_r$; $D_{\text{acc}} \gets \gamma D_{\text{acc}}$; $\text{all\_acc}\gets\text{False}$; \textbf{break}
    \EndIf
  \EndIf
\EndFor
\If{$\text{all\_acc}$} \State Append target bonus token at position $K+1$ to $\mathcal{Y}_r$ \EndIf
\State Update KV cache and block statistics; \Return $\mathcal{Y}_r, D_{\text{acc}}$
\end{algorithmic}
\end{algorithm}

\begin{figure*}[t]
  \centering
  \includegraphics[width=0.92\textwidth]{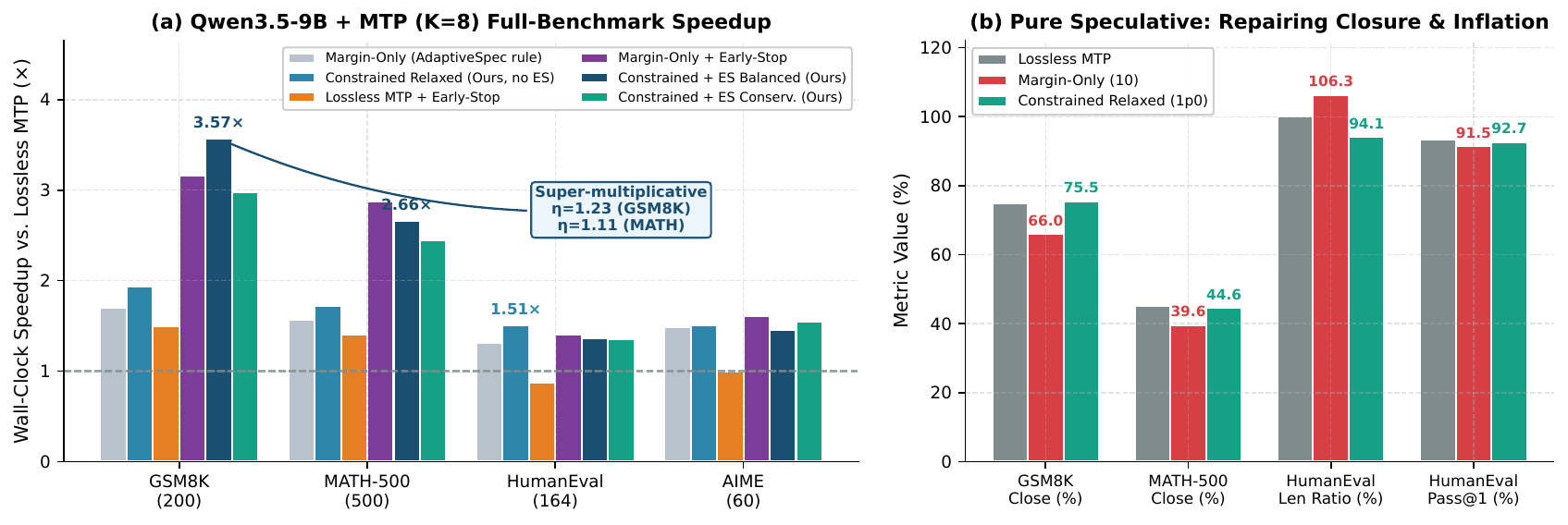}
  \caption{Full-benchmark speedup and anti-inflation repair on \texttt{Qwen3.5-9B + Native MTP ($K=8$)}.}
  \label{fig:app-exp2-main}
\end{figure*}

\begin{figure*}[t]
  \centering
  \includegraphics[width=0.92\textwidth]{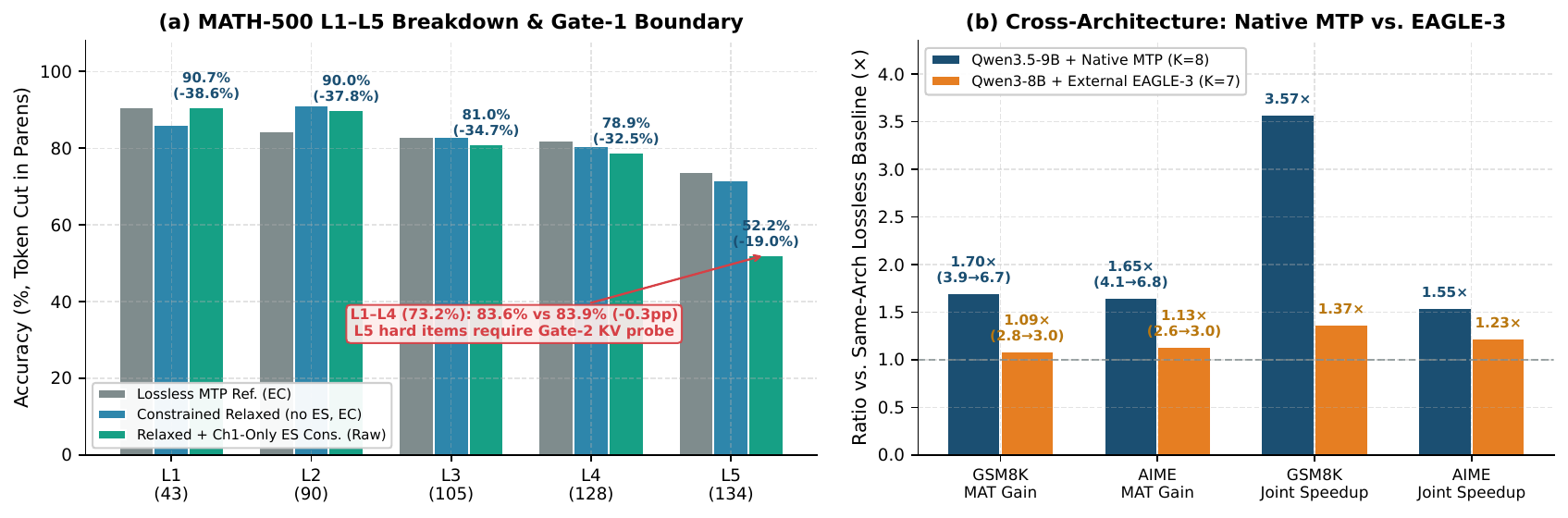}
  \caption{(a) MATH-500 L1--L5 accuracy breakdown showing why L5 requires Gate-2 active KV probing; (b) Cross-architecture comparison: Native MTP vs.\ External EAGLE-3.}
  \label{fig:app-exp2-cross}
\end{figure*}

\begin{table*}[t]
  \centering
  \caption{Full 4-benchmark constrained relaxed speculative verification + online early-stop ablation on \texttt{Qwen3.5-9B + Native MTP ($K=8$)}.}
  \label{tab:app-exp2-q35}
  \scriptsize
  \setlength{\tabcolsep}{4.0pt}
  \begin{tabular}{@{}llcccccc@{}}
    \toprule
    Benchmark & Policy & Raw / EC Acc.\ (\%) & Close (\%) & Len Ratio $\lambda_{\text{len}}$ & MAT & Rounds Ratio & Wall Time (\textbf{Speedup}) \\
    \midrule
    \multirow{6}{*}{GSM8K (200, 4K)}
      & Lossless Baseline (00) & 77.0 / \textbf{94.0} & 75.0 & 1.000$\times$ & 3.92 & 1.000$\times$ & 871.1\,s (1.00$\times$) \\
      & Margin-Only (10) & 78.5 / 94.5 & 66.0 & 0.991$\times$ & 6.60 & 0.588$\times$ & 512.9\,s (1.70$\times$) \\
      & Constrained Relaxed (1p0) & 79.0 / 91.0 & 75.5 & 0.906$\times$ & 6.59 & 0.539$\times$ & 450.2\,s (\textbf{1.94$\times$}) \\
      & Lossless + ES (01) & 92.0 / 92.0 & 100.0 & 0.672$\times$ & 4.30 & 0.611$\times$ & 580.8\,s (1.50$\times$) \\
      & Margin + ES (11) & 93.5 / 93.5 & 100.0 & 0.512$\times$ & 6.69 & 0.300$\times$ & 275.9\,s (3.16$\times$) \\
      & \textbf{Constrained + ES Bal.\ (1p1)} & \textbf{95.0 / 95.0} & \textbf{100.0} & \textbf{0.502$\times$} & 6.68 & \textbf{0.295$\times$} & \textbf{243.7\,s (3.57$\times$)} \\
    \midrule
    \multirow{7}{*}{MATH-500 (500, 5K)}
      & Lossless Baseline (00) & 45.0 / \textbf{81.2} & 45.2 & 1.000$\times$ & 4.31 & 1.000$\times$ & 3,420.0\,s (1.00$\times$) \\
      & Margin-Only (10) & 46.6 / 80.8 & 39.6 & 1.008$\times$ & 6.81 & 0.638$\times$ & 2,177.2\,s (1.57$\times$) \\
      & \textbf{Constrained Relaxed (1p0)} & 50.0 / \textbf{81.0} & 44.6 & 0.979$\times$ & 6.78 & 0.623$\times$ & 1,991.3\,s (\textbf{1.72$\times$}) \\
      & Lossless + ES (01) & 69.2 / 73.4 & 94.2 & 0.782$\times$ & 4.54 & 0.743$\times$ & 2,441.8\,s (1.40$\times$) \\
      & Margin + ES (11) & 73.4 / 73.6 & 99.6 & 0.619$\times$ & 6.87 & \textbf{0.389$\times$} & \textbf{1,190.9\,s (2.87$\times$)} \\
      & Constrained + ES Bal.\ (1p1) & 72.4 / 72.4 & 100.0 & 0.620$\times$ & 6.83 & 0.391$\times$ & 1,284.1\,s (2.66$\times$) \\
      & \textbf{Constrained + ES Cons.\ (1p1)} & \textbf{75.2} / 76.2 & 98.4 & 0.702$\times$ & 6.83 & 0.443$\times$ & 1,395.8\,s (2.45$\times$) \\
    \midrule
    \multirow{5}{*}{HumanEval (164, 3K)}
      & Lossless Baseline (00) & \textbf{93.3} / 93.3 & 99.4 & 1.000$\times$ & 4.57 & 1.000$\times$ & 204.4\,s (1.00$\times$) \\
      & Margin-Only (10) & 91.5 / 91.5 & 100.0 & 1.063$\times$ & 6.48 & 0.749$\times$ & 155.6\,s (1.31$\times$) \\
      & \textbf{Constrained Relaxed (1p0)} & \textbf{92.7} / 92.7 & 99.4 & \textbf{0.941$\times$} & 6.42 & \textbf{0.670$\times$} & \textbf{135.6\,s (1.51$\times$)} \\
      & Margin + ES (11) & 89.6 / 89.6 & 100.0 & 0.972$\times$ & 6.49 & 0.685$\times$ & 145.2\,s (1.41$\times$) \\
      & Constrained + ES Cons.\ (1p1) & 92.1 / 92.1 & 99.4 & 0.951$\times$ & 6.47 & 0.672$\times$ & 150.9\,s (1.36$\times$) \\
    \midrule
    \multirow{4}{*}{AIME (60, 6K)}
      & Lossless Baseline (00) & 5.0 / \textbf{45.0} & 0.0 & 1.000$\times$ & 4.11 & 1.000$\times$ & 671.4\,s (1.00$\times$) \\
      & Margin-Only (10) & 5.0 / 41.7 & 0.0 & 1.000$\times$ & 6.71 & 0.613$\times$ & 452.3\,s (1.48$\times$) \\
      & Constrained Relaxed (1p0) & 6.7 / 35.0 & 0.0 & 1.000$\times$ & 6.72 & 0.612$\times$ & 446.2\,s (1.51$\times$) \\
      & Constrained + ES Cons.\ (1p1) & 20.0 / 20.0 & 96.7 & 0.938$\times$ & 6.77 & 0.570$\times$ & 433.6\,s (1.55$\times$) \\
    \bottomrule
  \end{tabular}
\end{table*}

\begin{table*}[t]
  \centering
  \caption{Cross-architecture speculative control on \texttt{Qwen3-8B + External EAGLE-3 ($K=7$)} ($T=0.6$).}
  \label{tab:app-exp2-q3}
  \scriptsize
  \setlength{\tabcolsep}{4.0pt}
  \begin{tabular}{@{}llcccccc@{}}
    \toprule
    Benchmark & Policy & Raw / EC Acc.\ (\%) & Close (\%) & Len Ratio $\lambda_{\text{len}}$ & MAT & Rounds Ratio & Wall Time (\textbf{Speedup}) \\
    \midrule
    \multirow{6}{*}{GSM8K (200, 4K)}
      & Lossless Baseline (00) & 93.5 / \textbf{97.5} & 93.0 & 1.000$\times$ & 2.78 & 1.000$\times$ & 427.5\,s (1.00$\times$) \\
      & Margin-Only (10) & 91.5 / 95.5 & 93.5 & 0.975$\times$ & 3.04 & 0.890$\times$ & 392.5\,s (1.09$\times$) \\
      & Constrained Relaxed (1p0) & 92.5 / 95.5 & 91.5 & 0.984$\times$ & 3.06 & 0.895$\times$ & 416.2\,s (1.03$\times$) \\
      & Lossless + ES (01) & \textbf{96.0} / 97.0 & 98.5 & 0.796$\times$ & 2.75 & 0.803$\times$ & 334.1\,s (1.28$\times$) \\
      & \textbf{Margin + ES (11)} & \textbf{96.0} / 96.0 & 97.5 & 0.808$\times$ & 3.01 & \textbf{0.745$\times$} & \textbf{312.9\,s (1.37$\times$)} \\
      & Constrained + ES Bal./Cons.\ (1p1) & 93.5 / 95.0 & 96.0 & 0.819$\times$ & 3.02 & 0.755$\times$ & 324.2\,s (1.32$\times$) \\
    \midrule
    \multirow{5}{*}{AIME (60, 6K)}
      & Lossless Baseline (00) & 21.7 / \textbf{36.7} & 16.7 & 1.000$\times$ & 2.60 & 1.000$\times$ & 730.0\,s (1.00$\times$) \\
      & Margin-Only (10) & 15.0 / 31.7 & 18.3 & 0.997$\times$ & 2.92 & 0.889$\times$ & 662.6\,s (1.10$\times$) \\
      & Constrained Relaxed (1p0) & 18.3 / 33.3 & 20.0 & 0.999$\times$ & 2.90 & 0.895$\times$ & 666.6\,s (1.10$\times$) \\
      & Margin + ES (11) & 23.3 / 33.3 & 66.7 & 0.939$\times$ & 2.92 & 0.836$\times$ & 601.9\,s (1.21$\times$) \\
      & \textbf{Constrained + ES Bal.\ (1p1)} & \textbf{26.7 / 35.0} & 60.0 & 0.940$\times$ & \textbf{2.95} & \textbf{0.830$\times$} & \textbf{595.5\,s (1.23$\times$)} \\
    \bottomrule
  \end{tabular}
\end{table*}

\section{Unified \texorpdfstring{$2\times 2$}{2x2} MTP Synergy and Causal Granularity Ablations}
\label{app:synergy}

Figure~\ref{fig:app-exp4} and Table~\ref{tab:app-exp4} report the full 2$\times$2 unified synergy between single-model DualGate Conservative (explicitly accounting for $22.34\,\text{ms}$/call probe overhead) and lossless Native MTP ($K=4$). Table~\ref{tab:app-granularity} details the trigger granularity ablation on length-subsampled checkpoints.

\begin{figure*}[t]
  \centering
  \includegraphics[width=0.90\textwidth]{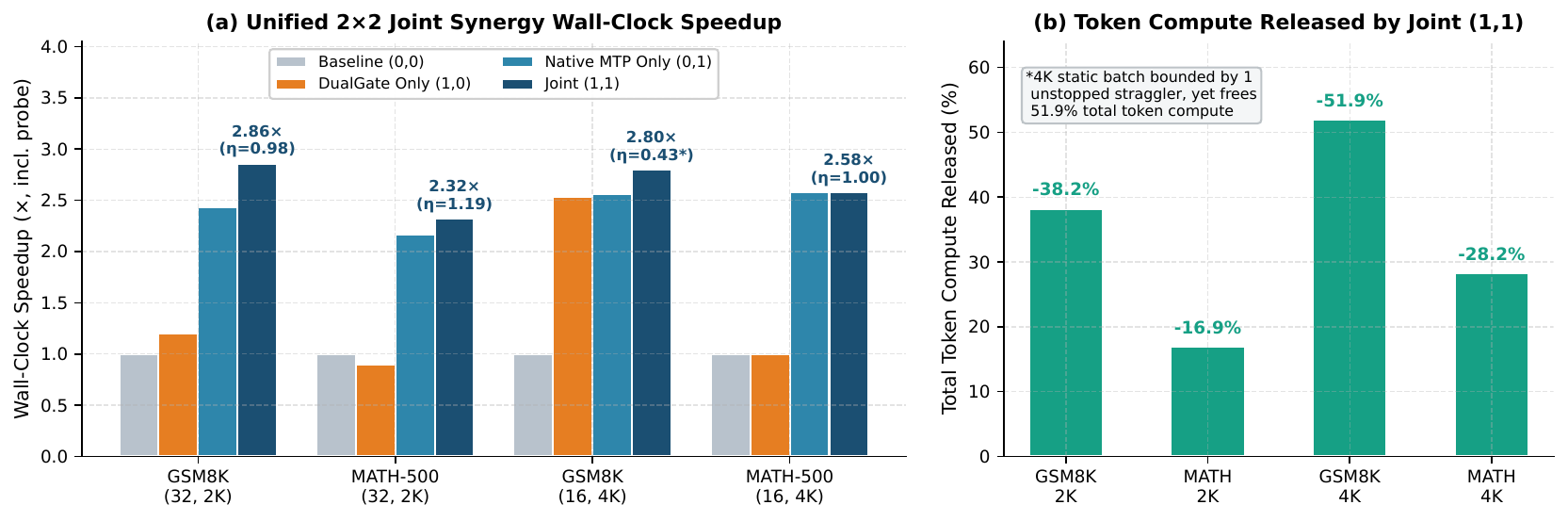}
  \caption{Unified \texttt{Qwen3.5-9B + Native MTP ($K=4$)} 2$\times$2 wall-clock synergy and total token compute release.}
  \label{fig:app-exp4}
\end{figure*}

\begin{table}[ht]
  \centering
  \caption{Unified \texttt{Qwen3.5-9B} 2$\times$2 joint synergy wall-clock results (incl.\ $0.38$--$0.76\,\text{s}$ probe overhead).}
  \label{tab:app-exp4}
  \scriptsize
  \setlength{\tabcolsep}{2.2pt}
  \resizebox{\columnwidth}{!}{%
  \begin{tabular}{@{}lccccc@{}}
    \toprule
    Static Batch & Base (0,0) & DualGate (1,0) & MTP (0,1) & \textbf{Joint (1,1)} & Save / $\eta$ \\
    \midrule
    GSM8K (32, 2K) & 109.7\,s & 91.4\,s (1.20$\times$) & 45.1\,s (2.43$\times$) & \textbf{38.3\,s (2.86$\times$)} & $-38.2\%$ / \textbf{0.981} \\
    MATH (32, 2K) & 99.4\,s & 110.7\,s (0.90$\times$) & 45.8\,s (2.17$\times$) & \textbf{42.9\,s (2.32$\times$)} & $-16.9\%$ / \textbf{1.189} \\
    GSM8K (16, 4K) & 194.1\,s & 76.8\,s (2.53$\times$) & 75.9\,s (2.56$\times$) & \textbf{69.3\,s (2.80$\times$)} & \textbf{$-51.9\%$} / 0.433 \\
    MATH (16, 4K) & 196.3\,s & 196.0\,s (1.00$\times$) & 76.2\,s (2.58$\times$) & \textbf{76.1\,s (2.58$\times$)} & \textbf{$-28.2\%$} / \textbf{1.000} \\
    \bottomrule
  \end{tabular}}
\end{table}

\begin{table}[ht]
  \centering
  \caption{Trigger ablation on length-subsampled checkpoints (\texttt{Qwen3.5-9B}, single model, Balanced). Reported as Acc.\ / Token Save.}
  \label{tab:app-granularity}
  \scriptsize
  \setlength{\tabcolsep}{2.2pt}
  \resizebox{\columnwidth}{!}{%
  \begin{tabular}{@{}lcccc@{}}
    \toprule
    Trigger Granularity & GSM8K & MATH-500 & AIME & AIME Calls (ms) \\
    \midrule
    \texttt{fixed\_stride\_128} & 92.5\% / -83.3\% & 83.6\% / -63.9\% & 42.1\% / -26.3\% & 6.83 (152.5\,ms) \\
    \textbf{\texttt{fixed\_stride\_256}} & \textbf{93.5\%} / -74.9\% & \textbf{84.8\%} / -57.6\% & \textbf{45.0\%} / -22.6\% & 3.77 (84.2\,ms) \\
    \textbf{\texttt{paragraph\_boundary}} & 92.5\% / \textbf{-82.2\%} & 84.6\% / \textbf{-62.0\%} & 42.9\% / \textbf{-24.8\%} & \textbf{2.98 (66.7\,ms)} \\
    Reflection Keyword & 92.0\% / -83.1\% & 83.8\% / -63.5\% & 42.1\% / -26.2\% & 6.13 (137.0\,ms) \\
    \bottomrule
  \end{tabular}}
\end{table}

\section{Benchmark Splits and Reproducibility Details}
\label{app:repro}

Table~\ref{tab:app-splits} lists all frozen zero-overlap dataset splits constructed via normalized stem hashing (seed 42). All Channel-2 active KV probes use rank $r=8$, $\alpha=16$ Q/K/V gated LoRA adapters exclusively on the 8 full-attention anchor layers of \texttt{Qwen3.5-9B} ($1{,}986{,}817$ trainable parameters), trained across seeds $\{42, 43, 44\}$ with class-weighted binary cross-entropy and calibrated via positive-slope Platt scaling on the independent 150-problem calibration split prior to threshold freezing.

\begin{table}[ht]
  \centering
  \caption{Frozen zero-overlap benchmark splits (0 stem overlap across all pairs).}
  \label{tab:app-splits}
  \scriptsize
  \setlength{\tabcolsep}{2.6pt}
  \resizebox{\columnwidth}{!}{%
  \begin{tabular}{@{}llcc@{}}
    \toprule
    Split & Source & Problems (Rollouts) & Role \\
    \midrule
    Train & GSM8K (140) + MATH L1--L5 (210) & 350 (700) & Fit Ch1 \& train Ch2 \\
    Calibration & GSM8K (60) + MATH L1--L5 (90) & 150 (300) & Platt cal.\ \& thresholds \\
    GSM8K-Test & GSM8K fixed core split & 200 (200) & Easy overthinking test \\
    MATH-500 & MATH Level 1--5 benchmark & 500 (500) & Mixed difficulty \\
    AIME 24+25 & AIME 2024 (30) + 2025 (30) & 60 (240) & Zero-shot hard OOD \\
    HumanEval & OpenAI Python unit tests & 164 (164) & Open code safety \& pass@1 \\
    Holdout & Untouched GSM8K remainder & 300 (300) & One-shot confirmative test \\
    \bottomrule
  \end{tabular}}
\end{table}

\fi

\end{document}